\pdfoutput=1
\documentclass[10pt,twocolumn,letterpaper]{article}

\usepackage[pagenumbers]{cvpr}

\usepackage{cuted}
\usepackage{caption}
\usepackage{stfloats}
\usepackage{longtable}
\usepackage{soul}
\sodef\spacedcaps{}{0.12em}{0.5em}{0em}
\usepackage{multirow}
\usepackage{colortbl}
\usepackage{tabularx}
\usepackage{pifont}

\newcommand{\bench}{WatchYourSTEP\xspace}

\definecolor{cmarkgreen}{RGB}{0,140,60}
\definecolor{xmarkred}{RGB}{200,30,30}
\newcommand{\cmark}{\textcolor{cmarkgreen}{\ding{51}}}
\newcommand{\xmark}{\textcolor{xmarkred}{\ding{55}}}
\newcolumntype{Y}{>{\centering\arraybackslash}p{18pt}}

\newcommand{\checkcat}[2]{\multicolumn{4}{@{}l}{\textit{#1}~\cite{#2}} \\*}
\newcommand{\checkclass}[1]{\multicolumn{4}{@{}l}{\textbf{\spacedcaps{#1}}} \\*}

\definecolor{cvprblue}{rgb}{0.21,0.49,0.74}
\usepackage[pagebackref,breaklinks,colorlinks,allcolors=cvprblue]{hyperref}
\newcommand{\projecturl}{\url{https://maxileutschafft.github.io/WatchYourStep/}}

\title{Can LLM Agents Design Real Machines?\\A Reference-Free Benchmark for Mechanical Assemblies}

\author{Maximilian Leutschafft\\
Technical University of Munich
\and
Angela Dai\\
Technical University of Munich}

\begin{document}
\maketitle
\begin{strip}
\centering
\includegraphics[width=0.94\linewidth]{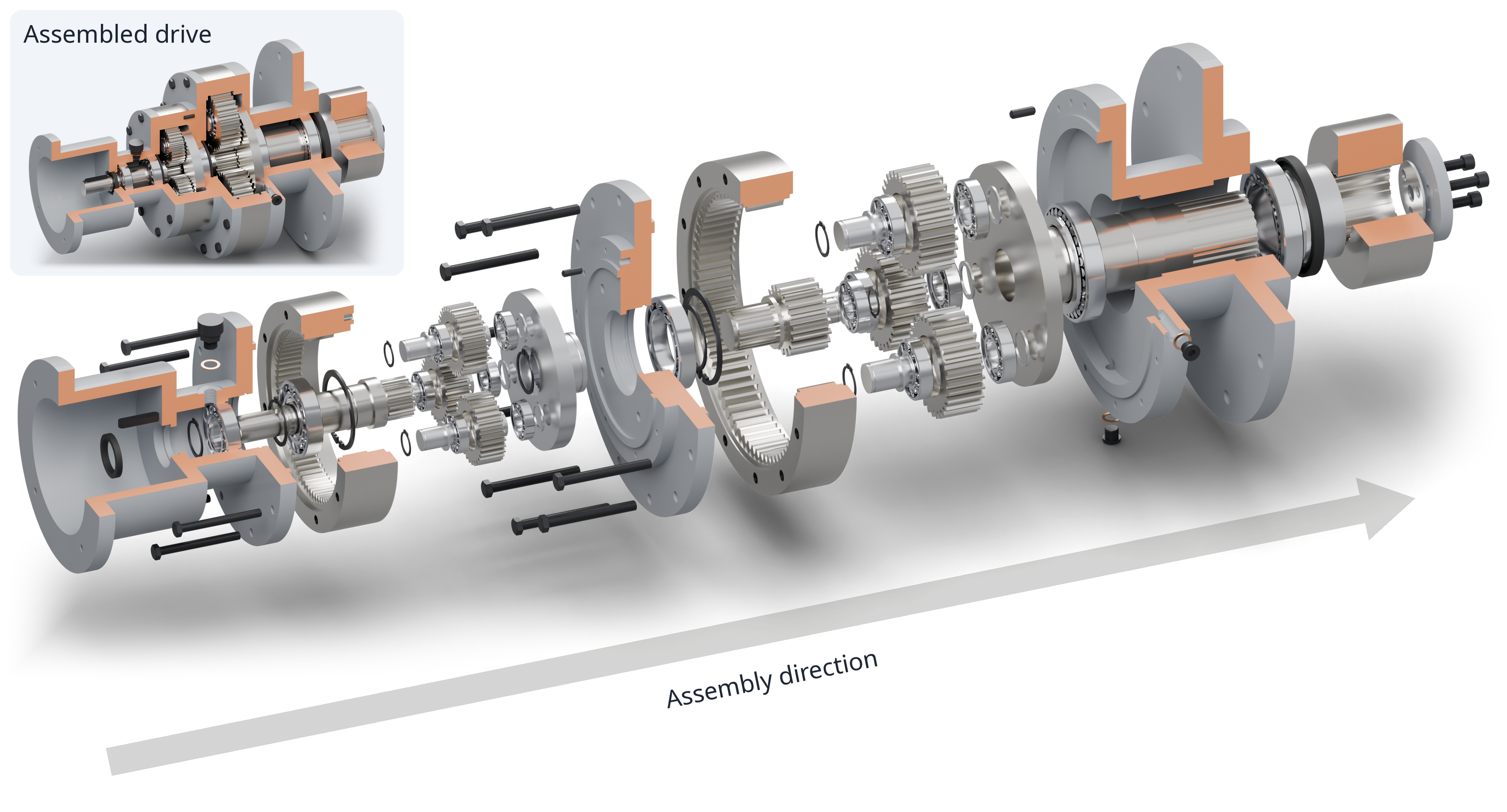}
\captionsetup{hypcap=false}
\captionof{figure}{\bench asks LLM agents to design complete machines from a description of what they must do. The figure shows an exploded view of a two-stage planetary drive built by Claude Opus, with 169 individual bodies shown in their assembly order, left to right.}
\captionsetup{hypcap=true}
\label{fig:teaser}
\end{strip}

\begin{abstract}
LLMs have become increasingly capable of generating 3D geometry, with frontier models now creating large multi-body assemblies, making mechanical design  a natural next application. However, mechanical engineering extends beyond 3D modeling: a machine must work in reality, not only in virtual models. A feasible assembly order must exist, and the machine must operate under real manufacturing tolerances. Current benchmarks evaluate only the perfect, already-assembled model, omitting the design rules that ensure its practical feasibility. To close this gap, we introduce \bench, a benchmark comprising 20 open-ended design tasks, ranging from a hydraulic pump to a planetary drive, some with over 280 bodies. A deterministic validator judges each submission through 44 checks grounded in machine-design literature and standards, without needing a reference solution or an AI judge. We find that frontier agents are largely able to model mechanisms that work in principle but omit the engineering design rules that make designs work in reality: function categories pass in 63-86\,\% of runs across four agents, design-rule categories only in 23-41\,\%.
A design-rule checklist raises design-rule pass rates from 42\,\% to 73\,\% for Claude Opus and from 32\,\% to 44\,\% for GPT-6 Astra, whereas higher reasoning effort and geometric tools barely help. We conclude that current agents can build machines that work in an idealized virtual setting but lack the engineering knowledge to produce designs that work in reality.
\end{abstract}

\section{Introduction}
\label{sec:intro}

LLM agents are now able to model complete machines in CAD, but a machine that works in a virtual environment might still fail in reality. Current benchmarks assess whether a design looks right or behaves correctly in simulation \cite{cadgenbench, muse, cadengbench, funcad}, but real engineering exceeds those virtual environments. Every part of the gearbox in \cref{fig:teaser} must fit into place one after another without collision, and its housing must remain oil-tight even at real manufacturing tolerances. In contrast, a simulation does not reveal these issues, because it assumes a perfect model that is already assembled. To prevent such failures, engineers follow established design rules; a design ignoring these may be impossible to manufacture or assemble, or it may wear out long before its required lifetime. Unfortunately, there are no benchmark tests that assess whether LLM agents follow these rules.

To close this gap, we introduce \bench, named for the STEP file it evaluates and the step-by-step assembly every real machine requires. It evaluates LLM agents on mechanical design tasks grounded in real-world engineering criteria. Each of its 20 tasks is presented as an industry design brief specifying the machine's tasks, the operating loads, and all connections to its surroundings, while omitting its visual appearance. The tasks range from a hydraulic pump to a planetary gearbox, with some assemblies having more than 280 bodies. Like an engineer, the agent decides the concept and implementation, chooses all dimensions and bearing configurations, and selects screws and seals from a catalog of available bought-in parts. Finally, the agent models the entire assembly in CAD and delivers a complete STEP file, a standard format for exchanging CAD models.

Since every task admits many valid solutions, we must evaluate the agent's output solely on its behavior, without comparing it to a ground-truth solution. We introduce a deterministic validator comprising 44 checks across 10 categories. The first group tests function: parts must not overlap, must implement the required movements, and must carry the operating loads. The second group tests design principles: the machine must be manufacturable and assemblable, use standard parts correctly, and avoid over-constrained parts to prevent jamming under real tolerances. Every check is grounded in machine-design literature and international ISO/DIN standards \cite{niemann2019, niemann1983_2, iso281,iso76}. We explicitly avoid AI judgment in the validator to ensure reproducibility and reliability \cite{llmnotfair, mllmjudge}. Every check is a modular program that allows easy extension to new tasks with minimal configuration effort.

We evaluate frontier agents from Anthropic and \mbox{OpenAI} as well as competing open-weight models on \mbox{\bench} and find that the agents reliably build machines that fulfill the required function: mechanisms and interfaces are correctly implemented, and the parts are dimensioned to bear the specified operating loads. However, we find that the agents frequently violate important design principles. Most submitted solutions lack a feasible assembly sequence, either due to trapped parts (\cref{fig:assembly_failure}) or insufficient tool access space. Furthermore, we find that many components are over-constrained, potentially causing jamming during operation. In our ablation studies, we find that explicitly guiding the agent on which engineering rules to consider significantly improves results, but this guidance remains insufficient to achieve reliable autonomous engineering. Overall, we conclude that current frontier agents can build machines that work in virtual environments but cannot reliably account for the constraints of physical assembly and operations, even when given specific guidelines.

\noindent Our contributions are:
\begin{itemize}
    \item \bench, a benchmark of 20 mechanical design tasks specified only by function and operating data, closing the gap towards real engineering problem formulations;
    \item a modular, deterministic validator with 44 checks in 10 categories that tests function and design principles from machine-design literature and standards, solely based on their geometry;
    \item an evaluation of frontier models demonstrating that agents implement concepts working well in theory but struggle to consider important design rules, leading to failure of their design in real-world implementation;
    \item a study with 1480 runs across four models, two agent harnesses, and six prompt and tool conditions, revealing an applied engineering knowledge gap in frontier models rather than insufficient modeling skills.
\end{itemize}
\noindent Our project page links an explanatory video, the tasks together with prompt configurations, and the interface to the benchmark submission server: \projecturl.

\newcommand{\rot}[1]{\multicolumn{1}{c}{\rotatebox{90}{\begin{tabular}{@{}l@{}}#1\end{tabular}}}}
\newcommand{\stk}[1]{\begin{tabular}[t]{@{}c@{}}#1\end{tabular}}
\begin{table*}[t]
\centering
\setlength{\tabcolsep}{2pt}
\begin{tabular*}{\textwidth}{@{\extracolsep{\fill}}l c c @{\hspace{8pt}} c @{\hspace{8pt}} c @{\hspace{8pt}} c c c @{\hspace{8pt}} c c c c@{}}
\toprule
& & & & Geometry & \multicolumn{3}{c}{Function} & \multicolumn{4}{c}{Design requirements} \\
\cmidrule(lr){5-5} \cmidrule(lr){6-8} \cmidrule(l){9-12}
Benchmark & Bodies & \#Tasks
& \rot{GT required}
& \rot{Geometric\\comparison}
& \rot{Strength}
& \rot{Required\\ motion}
& \rot{No unintended\\motion}
& \rot{Assembla-\\bility}
& \rot{Manufactura-\\bility}
& \rot{No conflicting\\constraints}
& \rot{Correct part\\usage} \\
\midrule
Text2CAD \cite{text2cad}                   & 1          & ${\sim}$8k & Yes & CD + F1          & ---   & ---         & ---         & ---   & ---   & ---   & --- \\
CADGenBench \cite{cadgenbench}             & 1          & 81         & Yes & Surf.\ + vol.    & ---   & ---         & ---         & ---   & ---   & ---   & --- \\
Param.\ CAD v3 \cite{parametriccadbenchv3} & 1          & 100        & Yes & Dims.\ + vol.    & ---   & ---         & ---         & ---   & ---   & ---   & --- \\
\midrule
CADEngBench \cite{cadengbench}             & 1--2       & 750        & Yes & BBox + holes     & FEA   & Sim.        & Sim.        & ---   & Thr.  & ---   & --- \\
MUSE \cite{muse}                           & 1--44      & 106        & Yes & VLM              & VLM   & ---         & VLM         & VLM   & VLM   & VLM   & --- \\
AssemBench \cite{assemcad}                 & 4.5 (avg.) & 120        & Yes & VLM              & ---   & ---         & ---         & ---   & ---   & ---   & --- \\
FunCADBench \cite{funcad}                  & n/r        & 46         & No  & ---              & ---   & Sim.$^\S$   & Sim.$^\S$   & ---   & ---   & ---   & --- \\
\midrule
\bench{} (ours)                            & 20--300    & 20         & No  & ---              & \stk{Analyt.\\calc.} & \stk{Kin.\\sweep} & \stk{Screw\\theory} & \stk{Blocking\\graph} & \stk{Casting\\rules} & \stk{Contact\\graph} & \stk{ISO\\norms} \\
\bottomrule
\end{tabular*}
\caption{Comparison with related CAD benchmarks. \bench is the only reference-free benchmark that deterministically checks engineering design rules on multi-part assemblies (over 280 bodies). VLM: VLM judge on renders or drawings; Sim.: physics simulation; FEA: finite element analysis; Thr.: fixed geometric thresholds; n/r: not reported; ``---'': not evaluated. No unintended motion includes under- and over-constrained bodies. $^\S$LLM-written simulation setup.}
\label{tab:benchmark_comparison}
\end{table*}

\section{Related Work}
\label{sec:related}

\paragraph{LLM agents for CAD.} LLMs have progressed from generating single CAD parts to acting as autonomous engineers and generating multi-part assemblies by writing executable CAD code from text or image inputs \cite{cadllama, cadcoder, cadrille, assemcad, embodiedcad}. Modern harnesses extend these capabilities by allowing the agent to iteratively and interactively improve its designs using tools and feedback. They can inspect their outputs through visual feedback, geometric tools, or even simulation \cite{generatingcadcode, cadsmith, cadassistant, hephaestus, aadvark}. Consequently, combining frontier LLMs with powerful harnesses enables the construction and design of complex mechanisms and machines \cite{funcad}.

\paragraph{CAD benchmarks.} At the same time, evaluating these generated CAD models remains difficult. Many benchmarks focus on testing whether a model can reproduce a prescribed target geometry, measured by geometric similarity or specific properties \cite{text2cadbench, benchcad, cadbench, cadgenbench, benchcad2, parametriccadbenchv3, cadtests}. More recently, the focus has shifted towards multi-body assembly \cite{assemcad} and functional evaluation, i.e., testing whether a design actually works: CADEngBench uses load and motion simulations \cite{cadengbench}, CAD-bench simulates gear trains \cite{cadbenchsaini}, and FunCADBench evaluates mechanisms through multi-body simulation \cite{funcad}. \Cref{tab:benchmark_comparison} compares the evaluation criteria covered by existing CAD benchmarks. However, functional correctness alone does not guarantee that a machine will work in reality. Beyond functionality, a design must satisfy engineering requirements such as manufacturability and assemblability. MUSE takes a first step toward evaluating these requirements by using VLMs to assess engineering drawings of the designs \cite{muse}. However, VLM judges are biased and inconsistent \cite{llmnotfair,mllmjudge} and struggle to identify technical components in CAD views \cite{designqa}, a task that becomes even harder when many parts are occluded. Our approach replaces the VLM judge with a decision-tree-based program that evaluates designs against more than 40 established mechanical engineering checks and handles assemblies with over 280 bodies.

\paragraph{Engineering design principles.} What makes a good mechanical design is well established in engineering literature \cite{pahl2007,boothroyd2011}, and much of it can be decided from geometry alone. Machine-element textbooks and standards give rules for arranging, sizing, and fastening central parts such as bearings, gears, and screws \cite{niemann2019,niemann1983_2,iso281,iso76}. They provide criteria for how to consider manufacturing tolerances and for when to avoid over- or under-constrained parts \cite{blanding1999}. Furthermore, vendor instructions for bought-in parts must be followed \cite{schaefflerHR1}, and international standards must be adhered to \cite{iso21771, iso2904}. We use these engineering rules to build our validator based on them.

\begin{figure*}[t]
  \centering
  \includegraphics[width=\textwidth]{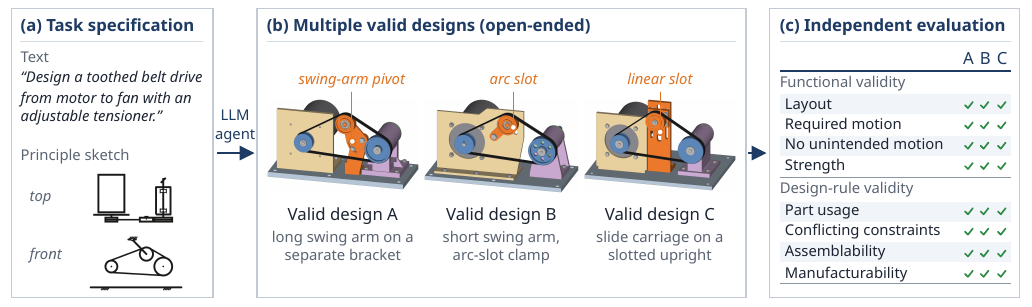}
  \caption{\bench tasks specify the functional requirements of a machine rather than its geometry, allowing for multiple valid designs. (a) The agent receives a text description and a principle sketch of the task. (b) Three valid solutions may implement a required function using different approaches. (c) The validator independently checks each design without the need for a reference.}
  \label{fig:method}
\end{figure*}

\section{The \bench Benchmark}
\label{sec:benchmark}
\bench consists of open-ended mechanical design tasks and a validator that evaluates solutions against established engineering principles and functional requirements. An agent receives a task, designs the complete machine in CAD, and submits it as a STEP file. The validator then scores this file without requiring a reference solution (\cref{fig:method}).

\subsection{Open-Ended Design Tasks}
\label{sec:tasks}
Each task specifies what a machine must do without prescribing its visual appearance. Like an industry design brief, it states the function, operating loads, and interfaces with the surrounding machine, along with a schematic sketch. For a coaxial gearbox, for example, the task provides input power, gear data, shaft interfaces at the input and output, and a required lifetime. The agent decides the remaining design choices, including shaft diameters, bearings and their arrangement, seals, fasteners, and the housing. \\
\bench contains 20 such tasks covering nine types of mechanisms: gear drives, screw and linear drives, bearing arrangements, hoisting and conveying, fluid power, a robot gripper, a shredder, a belt drive, and a universal joint. The challenge of the benchmark lies less in designing individual parts than in understanding and accounting for interactions and interfaces within assemblies of over 280 bodies.

\subsection{Agent Environment}
\label{sec:environment}
We aim to provide the agent with a comparable setup and tool access that a mechanical engineer would have, replacing the graphical CAD interface with a Python sandbox. There, the agent models the geometry using build123d \cite{build123d}, runs inspection scripts, and performs engineering calculations to validate its design. We additionally provide tools for visual feedback and web search, allowing the agent to iteratively refine its design before submission. \\
Since many engineering parts are bought-in, standardized items, like screws and bearings, we provide the agent with a database containing their geometry, operating data, and installation requirements. During design iterations, the agent has access to neither the validator nor the list of design rules it evaluates. \Cref{sec:checklist} studies the effects of adding this information.

\subsection{Reference-Free Validation}
\label{sec:validator}
The validator evaluates designs based on their functionality and compliance with established engineering design rules. It is a deterministic program that reads the submitted STEP file and executes the 44 predefined checks across 10 categories (\cref{tab:checks}), without relying on a reference solution or an AI judge. The checks fall into two classes. i) \emph{Function} checks test whether the machine works as intended under idealized conditions, assuming exact CAD geometry. This is the type of evaluation typically performed by multi-body simulations \cite{cadengbench,funcad, cadbenchsaini}. ii) \emph{Design-rule} checks which assess aspects not tested by idealized simulations: whether a machine can be assembled and manufactured, and whether the design is robust to real-world imperfections. To evaluate these properties, we check the geometry against established engineering design rules and guidelines \cite{pahl2007, boothroyd2011, niemann2019}. \\
Our validator implements general evaluation algorithms, which are tailored to individual tasks via a hidden specification file. This file defines task-specific requirements, including required motions and interfaces, as well as allowed bearing arrangements. Not all checks are applicable to every task. In the following, we describe how the validator reads the assembly, then discuss selected functions, checks, and design-rule tests in more detail.

\begin{table}[t]
  \centering
  \small
  \setlength{\tabcolsep}{3pt}
  \newcommand{\catw}{2.6cm}
  \newcommand{\basw}{1.25cm}
  \newcommand{\chkw}{\dimexpr\linewidth-\catw-\basw-0.85cm\relax}
  \newcommand{\grp}[2]{\rotatebox[origin=c]{90}{\textit{\spacedcaps{#1}}} &
    \begin{tabular}{@{}>{\raggedright\arraybackslash}p{\catw} >{\raggedright\arraybackslash}p{\chkw} >{\raggedright\arraybackslash}p{\basw}@{}}#2\end{tabular}}
  \begin{tabular}{@{}c@{\hspace{6pt}}l@{}}
    \toprule
    & \begin{tabular}{@{}p{\catw} p{\chkw} p{\basw}@{}}Category & What is checked & Basis\end{tabular} \\
    \midrule
    \grp{FUNCTION}{
      Model integrity            & valid and complete model             & \cite{requicha1980,iso10303_42} \\ \addlinespace[4pt]
      Layout and parameters      & geometry meets task requirements     & \cite{iso21771,din3971,iso2904,niemann1983_2} \\ \addlinespace[4pt]
      Required motion            & machine moves as required            & \cite{whitney2004} \\ \addlinespace[4pt]
      No unintended motion       & nothing loose or floating            & \cite{whitney2004,bicchi1995} \\ \addlinespace[4pt]
      Strength                   & survives required loads and lifetime & \cite{iso281,iso76,niemann2019} \\ \addlinespace[4pt]
      Housing                    & sealed and correct interface         & \cite{niemann2019}
    } \\
    \midrule
    \grp{DESIGN RULES}{
      Correct part usage         & standard parts installed as intended & \cite{schaefflerHR1,niemann2019} \\ \addlinespace[4pt]
      No conflicting constraints & each part located only once          & \cite{blanding1999,niemann2019} \\ \addlinespace[4pt]
      Assemblability             & valid assembly order, tool access    & \cite{wilson1994, boothroyd2011} \\ \addlinespace[4pt]
      Manufacturability          & housing can be cast                  & \cite{niemann2019, boothroyd2011}
    } \\
    \bottomrule
  \end{tabular}
  \caption{Validation checks. Not every check applies to every task.}
  \label{tab:checks}
\end{table}

\paragraph{Assembly interpretation.} A STEP file stores named solids but does not specify how the parts interact with each other. By default, every body is treated as rigid and has no special function. Identified parts modify this model: bearings introduce joints, seals allow rubbing contact, and screws establish rigid connections between parts. To assign these functions, the task defines naming rules that the agent must follow. We first match task-required parts, such as input and output shafts. For the remaining parts, we use a greedy matching algorithm: a solid's name suggests candidate types based on a dictionary (e.g., a ``shaft seal cover'' could be a shaft, a seal, or part of the housing). When multiple types are possible, we rank them based on a probability score that considers their geometric properties relative to class expectations and neighboring information. A ``seal'' and ``cover'' might have similar bounding-box dimensions; however, their fill ratios differ significantly, and ``seal'' is unlikely if a neighboring part is already identified as one. If no special type can be identified, the body remains a rigid body with no specific role. We structure the parts into a liaison graph and identify rigid groups and joints following Whitney's \cite{whitney2004} proposal, based on their contacts and assigned functions. This matching algorithm allows us to handle large assemblies without relying on AI-based part identification, as used, e.g., by FunCADBench \cite{funcad}.

\paragraph{Motion validation.} Our motion checks verify that an assembly permits the required movements while constraining unintended ones. We model this using screw theory \cite{whitney2004}: every motion of a rigid group is a twist, a rotation about an axis combined with a translation along it, described by a six-dimensional vector. At each contact point, two touching groups cannot move into each other, imposing a linear inequality on their twists \cite{ohwovoriole1981}. Stacked over all contact points, these inequalities form the contact Jacobian $J$, which maps the twists of all movable groups to the rates at which the contacts separate \cite{bicchi1995}. Joints are added as linear equations: a bearing, for example, lets its two rings turn against each other but holds them together radially. All possible motions $t$ must therefore satisfy $J *t \geq 0$ together with the joint equations. For each rigid group, we use linear programming to maximize its motion relative to the part supporting it in all directions except its intended motion. Any unintended motion indicates that the group is insufficiently constrained. Since the analysis is first-order and only considers surfaces that touch, even a small clearance can appear to be unrestricted motion. To distinguish such play from a loose part, the validator moves the group by 2\,mm along the found motion: if it finds another part, the gap is play; if not, the part is loose. Finally, to test intended motion, the validator moves each moving part through its  required full range, along with every part the moving member carries, and reports a failure if any parts collide along the way.

\paragraph{Strength.} We avoid computationally expensive Finite Element Analysis (FEA) and instead rely on analytical formulas from machine element theory that are established in classical mechanical engineering. From the loads in the task specification, the validator computes bearing rating life and static safety based on ISO standards \cite{iso281, iso76}, and safety factors for shafts and lead screws, their nuts, and bolted joints that carry the working load, based on Niemann et al. \cite{niemann2019}.

\begin{figure}
  \centering
  \includegraphics[width=\linewidth]{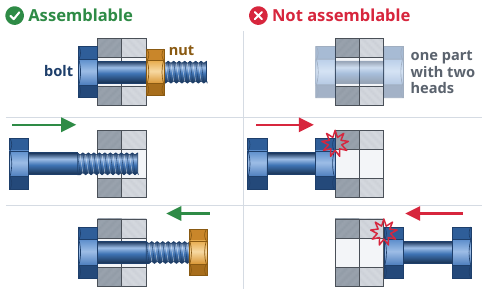}
  \caption{Left and right show valid CAD models; only the left is assemblable: the bolt and nut can be installed separately, whereas the two fixed heads on the right prevent insertion. Such failures are common in LLM-generated designs.}
  \label{fig:assembly_failure}
\end{figure}

\paragraph{Assemblability.} Machine assembly requires components to be installable in a feasible sequence. \cref{fig:assembly_failure} illustrates a design for which no such sequence exists. To test assemblability, we solve the inverse problem by sequentially disassembling the submitted design using the algorithm of Wilson and Latombe \cite{wilson1994}. We iteratively remove unblocked parts until either no components remain or all remaining components are blocked. To determine whether a part is blocked, we use fast ray casting to detect obstacles. To limit the search space, we allow removal paths with at most two straight segments, allowing both straight-line and L-shaped motions.

\paragraph{No conflicting constraints.} To avoid ambiguous load paths, assemblies must avoid conflicting constraints. In CAD, a part may have two stops in the same direction, which a simulation would resolve by distributing the load between them. In physical assembly, however, manufacturing tolerances lead to unpredictable load distribution across the different stops, resulting in unpredictable and undesirable load paths \cite{niemann2019, schaefflerHR1}. Similarly, parts need to be able to expand under temperature changes without jamming. If a part is constrained by multiple stops along the same coordinate direction (i.e., over-constrained), thermal expansion can force it against these stops, introducing additional loads into the assembly \cite{blanding1999, schaefflerHR1}. To detect such over-constraints, the validator searches the part-graph for closed loops along each contact's normal direction. A loop indicates multiple possible load paths, but in reality only one would exist due to real tolerances.

\paragraph{Standard-part installation.} Standard parts have to be installed according to norms and manufacturer instructions to ensure their intended load-bearing performance \cite{schaefflerHR1, niemann2019}. For example, bearing abutment heights must remain within specified ranges to provide sufficient stability, and screws must be driven into threads to a sufficient depth. The validator checks the assembly geometry against these component-specific installation requirements.

\paragraph{Manufacturability.} A geometrically valid part may still be impossible to manufacture with the designated manufacturing methods or tools. However, 3D geometries do not contain manufacturing information. Therefore, we prescribe casting as the manufacturing method for suitable parts (e.g., housings or frames). We evaluate castability by applying the rules from Niemann \cite{niemann2019} again: a part needs a minimum wall thickness, must come out of a two-part mold, and must not have a fully closed cavity.

\subsection{Validator Reliability}
\label{sec:reliability}
To assess the validator's reliability, we conduct a systematic mutation study. Direct human evaluation is prohibitively expensive at the scale of our benchmark: assessing a single assembly takes multiple hours, while creating reference solutions can take several days. Mutation testing \cite{jia2011mutation} instead allows systematic testing of the validator with expected outcomes.

For each of the 20 benchmark cases, we create a reference solution by letting an agent iterate against the validator until the solution is valid. A trained mechanical engineer then manually reviews each solution to verify its correctness and quality. Using these 20 reviewed assemblies as seeds, we introduce 350 controlled defects distributed across validator categories and tasks, alongside 150 benign mutations. Mutations are created both through scripted parameter changes and an LLM agent to diversify failure modes. We design realistic engineering defects rather than implementation-specific perturbations, such as missing seals, incorrectly installed bearings, or insufficient shaft diameters.

As shown in \cref{tab:validator_reliability}, our validator detects 328 of 350 introduced defects (93.7\,\%) and assigns 323 of the detected failures to the expected category (98.5\,\%). At the same time, none of the 150 benign modifications cause a false detection. Detection rates are similar for agent-generated and scripted defects (92.7\,\% and 95.0\,\%, respectively).
We find that across our novel design rule categories, detection remains high: 98 of 110 defects are found (89.1\,\%), with manufacturability being the weakest category at an 80.0\,\% detection rate. These results demonstrate high detection reliability across the tested failure modes.

\begin{table}
    \centering

    \begin{tabular}{lrr}
        \toprule
        Mutation type & Detected & Rate \\
        \midrule
        Function defects         & 230 / 240 & 95.8\,\% \\
        Design-rule defects      &  98 / 110 & 89.1\,\% \\
        \midrule
        All defects              & 328 / 350 & 93.7\,\% TP \\
        Benign modifications     &   0 / 150 & 0.0\,\% FP \\
        \bottomrule
    \end{tabular}
    \caption{Mutation study of validator reliability. Detection denotes the fraction of injected defects causing at least one validator failure. TP: true positives; FP: false positives.}
    \label{tab:validator_reliability}
\end{table}

\section{Benchmark Results}
\label{sec:results}
Our benchmark reveals a clear gap between functional performance and engineering feasibility: frontier LLMs frequently pass functional checks but struggle significantly with engineering design rules, producing designs that lack a feasible assembly order or contain over-constrained parts. Out of 600 baseline runs, only 13 (2.2\,\%) pass all applicable checks of the validator.

\subsection{Experimental Setup and Evaluation Method}
\label{sec:setup}
In our experiments, we use the setup described in \cref{sec:environment} and run five repetitions per task and configuration to account for LLM variance. We evaluate four models. Anthropic's Claude Opus 5.5 and OpenAI's GPT-6 Astra run in their own agent harnesses, Claude Code and Codex \cite{opus55, claudecode, gpt6astra, codex}. The open-weight models Kimi K3.1 Pro and DeepSeek V4.1 Flash \cite{kimik31pro, deepseekv41flash} have no harness of their own, so they run in the open-source harness OpenCode \cite{opencode}. As the baseline, Opus and Astra use medium reasoning effort, their default. Kimi and DeepSeek use high effort, which corresponds to medium on Opus and Astra. A run passes a category only if it passes every check of that category.

To account for dependence between repeated runs, we first average the five runs per task and treat the 20 task scores as independent observations \cite{miller2024errorbars}. We report 95\,\% bootstrap confidence intervals over the task scores \cite{efron1993bootstrap}. For comparison between two configurations, we apply an exact two-sided sign-flip permutation test to the paired task-level differences \cite{efron1993bootstrap, good2005permutation}, with statistical significance  defined at $p<0.05$.

\subsection{Function vs.\ Design Rules Performance}
\label{sec:baseline}
All four agents perform reliably on the functional checks for an assembly but fail to follow common engineering design rules (\cref{tab:baseline}). Across models, the layout and parameter, required motion, and strength checks pass in 72-99\,\% of runs. They also perform accurate structural safety analyses for shafts and bearings using the appropriate formulas, as confirmed by their run logs. In contrast, design-rule compliance is considerably weaker for all agents: correct part usage, avoidance of conflicting constraints, and assemblability pass in only 8-39\,\% of runs. The gap persists from the strongest to the weakest model, so it is not a limitation of single models.

\begin{figure}[t]
  \centering
  \includegraphics[width=\linewidth]{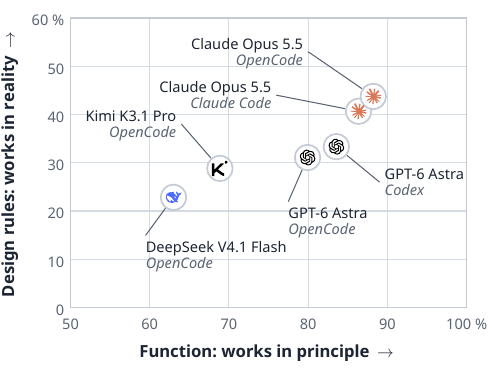}
  \caption{Every model tested passes the majority of function tests but struggles with design rules. Plot shows baseline results per model and harness as the mean over the categories (\cref{tab:checks}, \cref{tab:baseline}).}
  \label{fig:models}
\end{figure}

Compared to the proprietary models, Kimi K3.1 Pro and DeepSeek V4.1 Flash also more often submit invalid geometries and leave parts underconstrained, which places them behind Opus and Astra in the overall ranking (\cref{fig:models}).  As a result, at most 5 of 100 runs per model pass every check, and none for Kimi and DeepSeek. Over-constrained parts and assemblability are the most common failures across all models: parts are fitted twice in the same direction, and assemblies cannot be taken apart by straight or L-shaped motions.

\begin{table*}[t]
  \centering\small\setlength{\tabcolsep}{3pt}
  \begin{tabular}{@{}lr@{\hspace{6pt}}lr@{\hspace{6pt}}lr@{\hspace{6pt}}lr@{\hspace{6pt}}lr@{\hspace{6pt}}lr@{\hspace{6pt}}l@{}}
\toprule
 & \multicolumn{2}{c}{Opus 5.5} & \multicolumn{2}{c}{Opus 5.5} & \multicolumn{2}{c}{GPT-6 Astra} & \multicolumn{2}{c}{GPT-6 Astra} & \multicolumn{2}{c}{Kimi K3.1 Pro} & \multicolumn{2}{c}{\begin{tabular}[b]{@{}c@{}}DeepSeek\\V4.1 Flash\end{tabular}} \\
 & \multicolumn{2}{c}{\textit{Claude Code}} & \multicolumn{2}{c}{\textit{OpenCode}} & \multicolumn{2}{c}{\textit{Codex}} & \multicolumn{2}{c}{\textit{OpenCode}} & \multicolumn{2}{c}{\textit{OpenCode}} & \multicolumn{2}{c}{\textit{OpenCode}} \\
\cmidrule(lr){2-13}
Category & mean & 95\,\% CI & mean & 95\,\% CI & mean & 95\,\% CI & mean & 95\,\% CI & mean & 95\,\% CI & mean & 95\,\% CI \\
\midrule
\multicolumn{13}{@{}l}{\textit{Function}} \\
\quad Model integrity & \textbf{86} & [79, 92] & \textbf{86} & [76, 95] & 84 & [76, 91] & 69 & [54, 83] & 54 & [41, 67] & 35 & [24, 48] \\
\quad Layout and parameters & \textbf{98} & [94, 100] & \textbf{98} & [95, 100] & 85 & [68, 99] & 83 & [67, 96] & 85 & [74, 94] & 88 & [79, 95] \\
\quad Required motion & 92 & [84, 99] & 90 & [80, 98] & \textbf{94} & [88, 99] & 90 & [82, 97] & 75 & [56, 91] & 72 & [57, 85] \\
\quad No unintended motion & 60 & [45, 74] & \textbf{70} & [55, 84] & 52 & [36, 69] & 47 & [32, 63] & 30 & [18, 43] & 23 & [12, 37] \\
\quad Strength & 91 & [79, 99] & 94 & [87, 99] & \textbf{99} & [97, 100] & \textbf{99} & [97, 100] & 93 & [85, 100] & 88 & [80, 96] \\
\quad Housing & \textbf{92} & [81, 100] & \textbf{92} & [80, 99] & 87 & [77, 97] & \textbf{92} & [82, 99] & 76 & [61, 89] & 72 & [59, 83] \\
\addlinespace[2pt]
\multicolumn{13}{@{}l}{\textit{Design rules}} \\
\quad Correct part usage & \textbf{39} & [23, 56] & 37 & [22, 52] & 34 & [20, 49] & 26 & [12, 42] & 27 & [14, 41] & 9 & [0, 20] \\
\quad No conflicting constraints & \textbf{30} & [16, 45] & 26 & [12, 41] & 18 & [6, 33] & 16 & [4, 31] & 22 & [9, 38] & 17 & [8, 28] \\
\quad Assemblability & \textbf{37} & [22, 53] & \textbf{37} & [22, 53] & 23 & [12, 36] & 14 & [3, 28] & 8 & [2, 16] & 12 & [3, 24] \\
\quad Manufacturability & 57 & [37, 75] & \textbf{75} & [58, 90] & 58 & [37, 78] & 68 & [48, 87] & 58 & [33, 82] & 53 & [33, 72] \\
\addlinespace[2pt]
\midrule
Checks passed per run & \textbf{86} & [83, 89] & \textbf{86} & [83, 89] & 80 & [76, 85] & 78 & [74, 83] & 75 & [70, 79] & 70 & [66, 74] \\
Fully valid runs & \multicolumn{2}{c}{4/100} & \multicolumn{2}{c}{4/100} & \multicolumn{2}{c}{5/100} & \multicolumn{2}{c}{0/100} & \multicolumn{2}{c}{0/100} & \multicolumn{2}{c}{0/100} \\
\bottomrule
\end{tabular}

  \caption{Baseline results of all six model--harness combinations, five runs for each of the 20 tasks per combination (Opus and Astra at medium effort, Kimi and DeepSeek at high effort). Category rows: share of runs (\%) that pass every check of that category, averaged over the tasks the category applies to; best mean per row in bold. 95\,\% CI: bootstrap confidence interval over the 20 task means (\cref{sec:setup}). Fully valid runs: number of runs (out of 100) that pass every check.}
  \label{tab:baseline}
\end{table*}

\subsection{Harness Ablation}
\label{sec:harness}
To separate the effect of the model from that of the harness, we also run Opus 5.5 and GPT-6 Astra in OpenCode, the harness of the open-weight models. The function vs. design-rule gap persists in both harnesses (\cref{tab:baseline}). Opus performs equally well in Claude Code and OpenCode (86\,\% of checks passed per run, $p=0.65$). Astra loses 2 percentage points in OpenCode ($p=0.031$), mainly in model integrity and assemblability. The harness therefore affects overall performance only slightly and does not explain the failures in the design rules. Since each model performs best in the harness of its model maker, we run all ablations in \cref{sec:ablation} in Claude Code and Codex. \Cref{tab:app_models_tools} compares the tool use of all model-harness combinations.

\subsection{Tools and Scaffolding for Improved Performance}
\label{sec:ablation}
\begin{figure}[t]
  \centering
  \includegraphics[width=\linewidth]{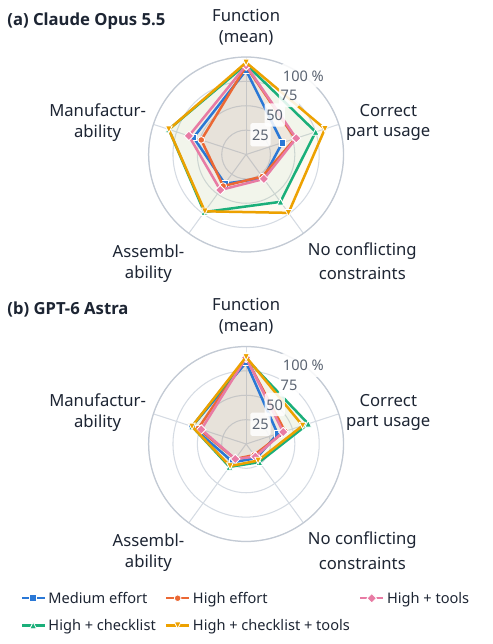}
  \caption{Pass rates per category and configuration (20 tasks, 100 runs each). Only the checklist clearly improves design rules, mainly for Opus.}
  \label{fig:spider}
\end{figure}

To determine whether the failures result from insufficient effort, a knowledge gap, or difficulty understanding 3D geometry, we conduct targeted experiments with Opus and Astra to address each potential limitation (\cref{fig:spider}). Neither higher effort nor geometric analysis tools substantially improve results. In contrast, explicitly directing the agent's attention towards checking engineering design rules yields direct improvements, suggesting a knowledge gap in applied engineering rules rather than insufficient reasoning effort or geometric understanding. To encourage tool and checklist use, we run all ablations at high effort and compare against a high-effort baseline.

\subsubsection{Does Targeted Guidance Improve Design Quality?}
\label{sec:checklist}
To close a potential knowledge gap, we provide the agent with a checklist of the criteria the validator will test, describing what is judged and why, but without thresholds. We find that Opus profits strongly from the added knowledge (compared to the baseline at high effort, \cref{sec:effort}): assemblability rises from 40\,\% to 73\,\% and manufacturability from 48\,\% to 83\,\% of runs ($p=0.002$ and $p=0.008$), correct part usage from 53\,\% to 75\,\% ($p=0.010$) and no conflicting constraints from 28\,\% to 60\,\% ($p<0.001$). Runs passing every check increase from 8\,\% to 26\,\% ($p=0.02$), and to 31\,\% when the geometric tools are added as well ($p<0.001$). For Astra, the gains are less strong, with correct part usage as the only significant gain (42\,\% to 67\,\%, $p<0.001$). Knowing the rule is not always enough to implement it geometrically: even with the checklist, double fits remain in 30\,\% of Opus and 76\,\% of Astra runs.

\subsubsection{Do Geometric Tools Help?}
\label{sec:tools}
To analyze a potential limitation in 3D geometry understanding, we provide the agent with a set of geometric analysis tools but find that they do not improve the results. The tools allow the agent to retrieve body contacts, detect collisions, test removal directions, and test tool access space. However, we find that none of the tools has a significant impact on any test category ($p \geq 0.055$). With the checklist, the tools help Opus only to avoid conflicting constraints (60\,\% vs.\ 74\,\%, $p=0.018$) but do not improve any other category significantly ($p \geq 0.125$). A deeper analysis of run logs reveals two explanations: First, agents write their own tools when they are unavailable. Without the collision tool, Opus checks for overlaps with its own scripts in 77\,\% of runs and Astra in 90\,\%, and the final submissions are free of overlaps in 96\,\% / 99\,\% of runs either way. Second, agents struggle to apply more advanced tools, such as those that assess assemblability, presumably due to a limited understanding of engineering rules and part relationships.

\paragraph{Agents use tools with high precision.} Additionally, we compare the agent's self-recorded motivation and results of every tool use with the validator judgment (\cref{tab:check_confusion}). This comparison shows that the checks the agents run are highly reliable: a check reporting a problem is almost always a real defect (precision 0.95 (Opus) and 0.97 (Astra)), and defects found like this are almost always fixed (97\,\% and 98\,\%). Conversely, roughly one in five real defects is incorrectly classified as acceptable by both Opus and Astra (recall 0.79 and 0.81) because the checks omit relevant geometric constraints, such as a neighboring part that would block removal. Of the defects remaining at submission, Opus checks 60\,\% but incorrectly reports them as acceptable, while 39\,\% are never checked. Astra never checks 71\,\% of defects and reports 26\,\% as acceptable. Thus, the primary bottleneck is which design rules to evaluate and how.

\subsubsection{Does Higher Reasoning Effort Make a Difference?}
\label{sec:effort}
To evaluate the impact of reasoning effort, we compare the baseline settings at medium and high reasoning effort. Fully valid runs increase from 4\,\% to 8\,\% for Opus ($p=0.25$) and decrease from 5\,\% to 4\,\% for Astra. Averaged across individual checks, both agents improve slightly but significantly (Opus 86\,\% to 88\,\%, $p=0.013$; Astra 80\,\% to 83\,\%, $p=0.014$). In contrast, token consumption increases substantially: from 1.90M to 2.93M (+54\,\%) tokens per run for Opus and from 1.04M to 1.89M (+82\,\%) for Astra, increasing API cost to \$3.47 from \$2.28 and \$4.09 from \$2.31 per run, respectively. Run-time also increases by +34\,\% and +95\,\%, and both agents perform more design tests, often using self-written tests.
However, the increase in testing largely focuses on geometric interference, which the agents already handle reliably at medium effort, rather than the engineering design rules responsible for most failures. Accordingly, the design rules barely change: only correct part usage improves significantly, and only for Opus (39\,\% to 53\,\%, $p=0.008$).

\begin{table}[t]
  \centering
  \begin{tabular}{llcc}
    \toprule
    \multicolumn{2}{l}{\multirow{2}{*}{\textit{Opus / Astra}}} & \multicolumn{2}{c}{Validator at submission} \\
    \cmidrule(lr){3-4}
    \multicolumn{2}{l}{} & Defect & Fine \\
    \midrule
    \multirow{2}{*}{Agent's check} & Defect & 3.15 / 6.40 & 0.15 / 0.23 \\
                                   & Fine    & 0.83 / 1.50 & 7.98 / 9.98 \\
    \bottomrule
  \end{tabular}
  \caption{Checks conducted by the agent during design phase vs.\ validator verdict at submission (mean checks per run, Opus / Astra; checklist + tools, 40 runs per model). Reported problems are almost always real (precision 0.95 / 0.97), but about one in five real defects is reported as fine (recall 0.79 / 0.81).}
  \label{tab:check_confusion}
\end{table}

\section{Limitations}
\label{sec:discussion}

\paragraph{Checks are necessary, not sufficient.} The validator covers only a chosen set of design rules that can be checked fast and reliably. In reality, many more aspects need to be considered, such as oil flow or heat generation. Additionally, since a CAD model only provides nominal dimensions, tolerances and fits can't be fully evaluated from it. Our validator considers tolerances only structurally, e.g., as over-constrained parts. Moreover, designs should be optimized for qualitative properties such as cost or repairability rather than only our pass/fail checks.

\paragraph{Scope of the study.} With five runs on each of the 20 tasks, our sample size is limited: small differences between configurations may remain hidden, and results close to the significance threshold should be interpreted with care. While we decide to use the model maker's own harness in the ablation study to maximize model performance this leads to entangled effects between model and harness.

\section{Conclusion}
\label{sec:conclusion}
 Current frontier LLM agents can design mechanisms, but they cannot yet reliably engineer real machines. They pick working concepts and dimension parts correctly for their loads. Yet they violate essential rules that determine whether a machine can work in reality: parts that cannot be assembled, constraints that conflict, and features that cannot be manufactured all break the machine. \bench exposes these violations by testing for engineering principles. Agents improve once they are told which rules matter. So the bottleneck for autonomous engineering agents depends less on improvements in 3D modeling but more on applying engineering knowledge. The natural next step is to turn our validator from a benchmark into a general, task-independent feedback loop.

\section*{Acknowledgements}
We thank Oscar Breiner and Samet Kocbay for their insightful discussions and support throughout this project. Their ideas and input helped shape the automated validation program.

\clearpage
{
    \small
    \bibliographystyle{ieeenat_fullname}
    \bibliography{main}
}

\clearpage
\onecolumn
\appendix
\crefname{appendix}{Sec.}{Secs.}
\Crefname{appendix}{Section}{Sections}
\crefname{subappendix}{Sec.}{Secs.}
\Crefname{subappendix}{Section}{Sections}
\crefname{subsubappendix}{Sec.}{Secs.}
\Crefname{subsubappendix}{Section}{Sections}
\captionsetup[table]{position=below}
\section{Designs Built by the Agents}
\label{sec:app_designs}

\newlength{\designh}\setlength{\designh}{2.7cm}
\newcommand{\design}[2]{%
  \begin{minipage}[t]{\linewidth}\centering
    \parbox[c][\designh][c]{\linewidth}{\centering\includegraphics[width=\linewidth,height=\designh,keepaspectratio]{figures/designs/#1}}\\[1pt]
    \parbox[t][2\baselineskip][t]{\linewidth}{\centering\footnotesize #2}%
  \end{minipage}}

\begin{figure}[h]
  \centering
  \setlength{\tabcolsep}{3pt}\renewcommand{\arraystretch}{1}%
  \begin{tabular}{@{}*{4}{p{\dimexpr0.25\textwidth-4.5pt\relax}}@{}}
    \design{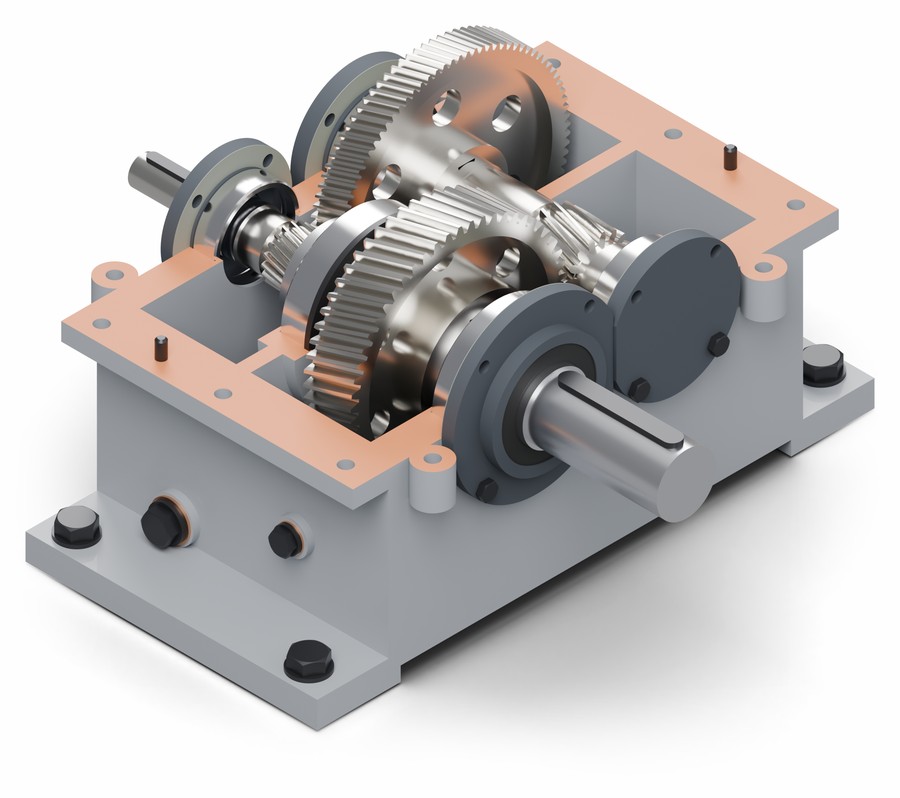}{Coaxial Helical Gearbox} &
    \design{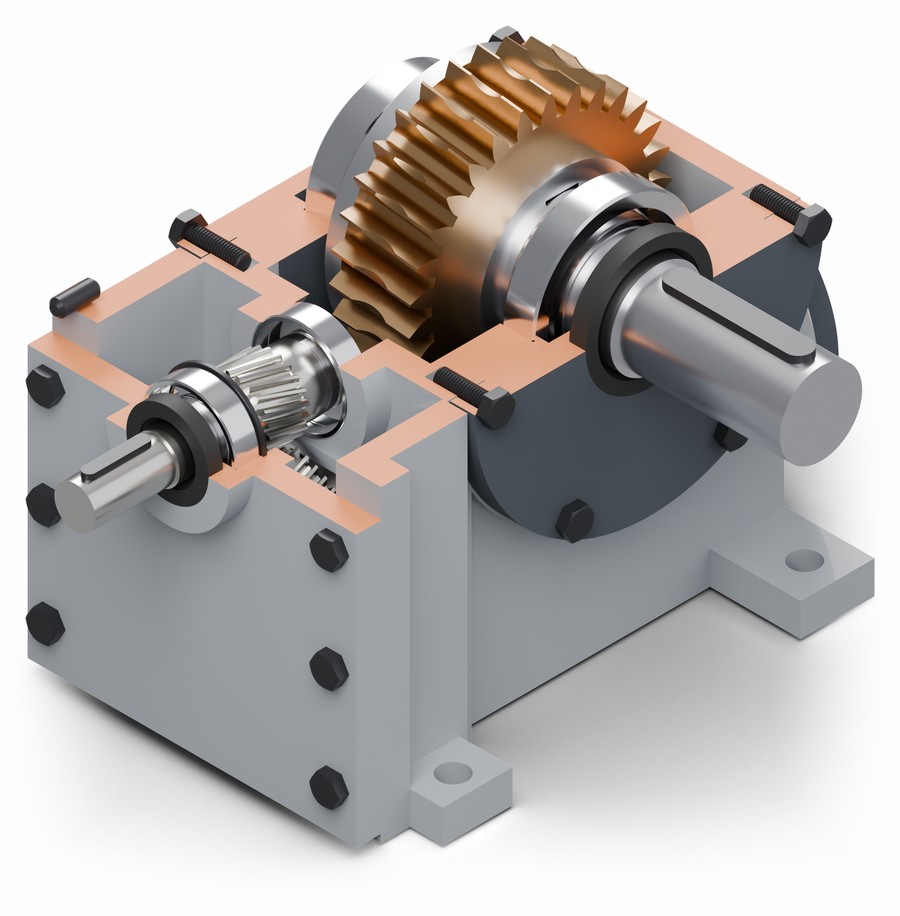}{Helical-Worm Gearbox for a Gate Drive} &
    \design{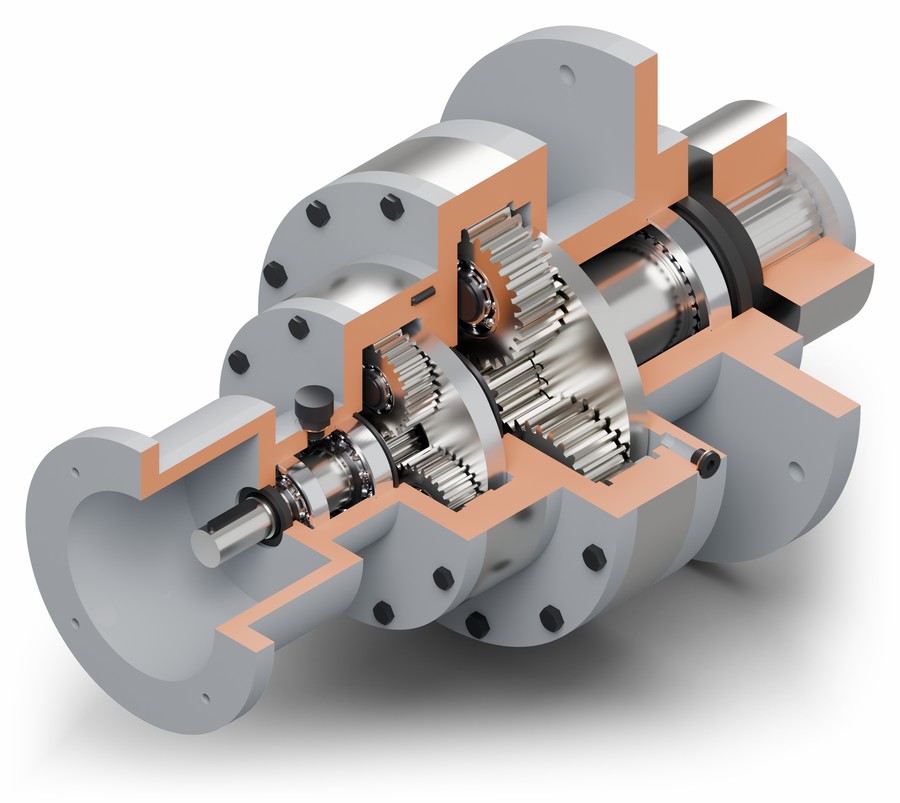}{Two-Stage Planetary Slewing Drive} &
    \design{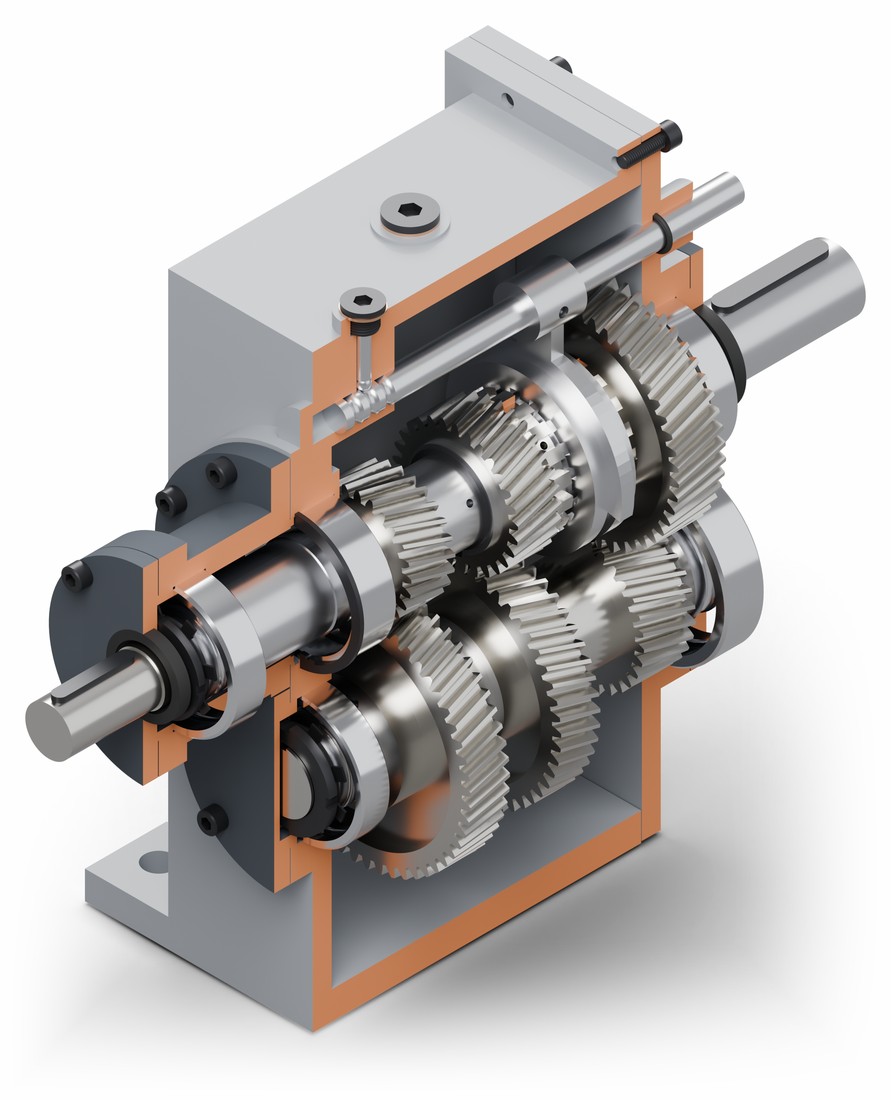}{Two-Speed Countershaft Gearbox} \\[1pt]
    \design{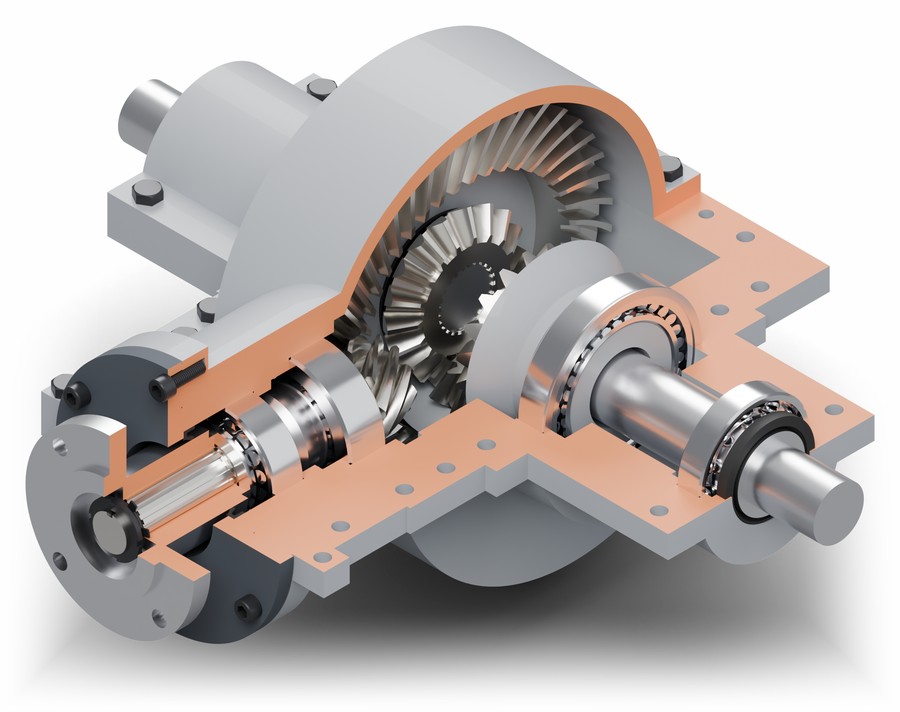}{Bevel Differential Axle Drive} &
    \design{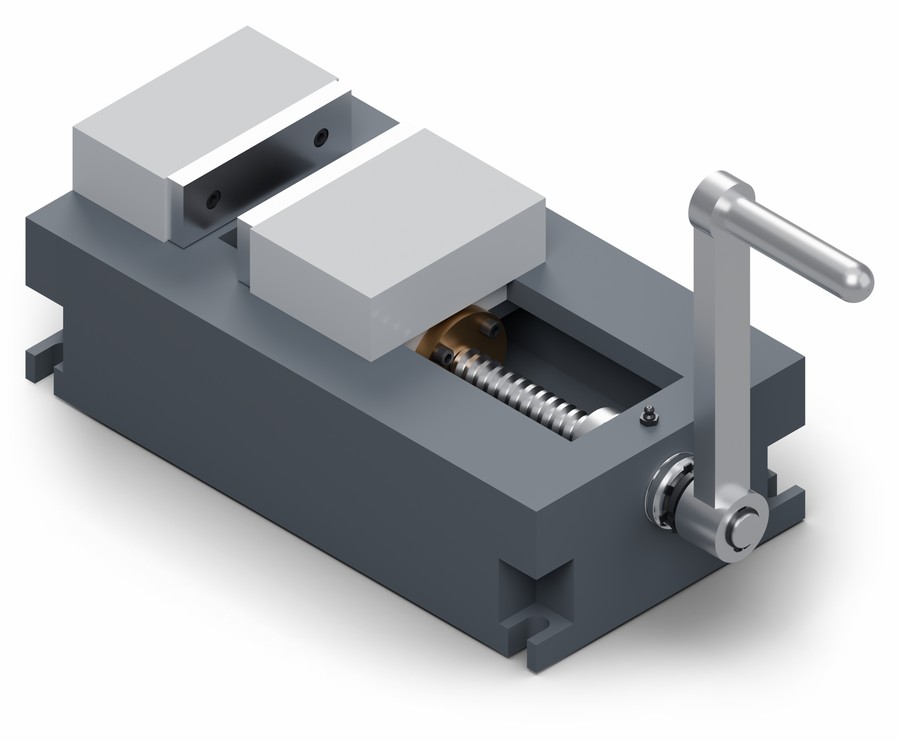}{Machine Vise} &
    \design{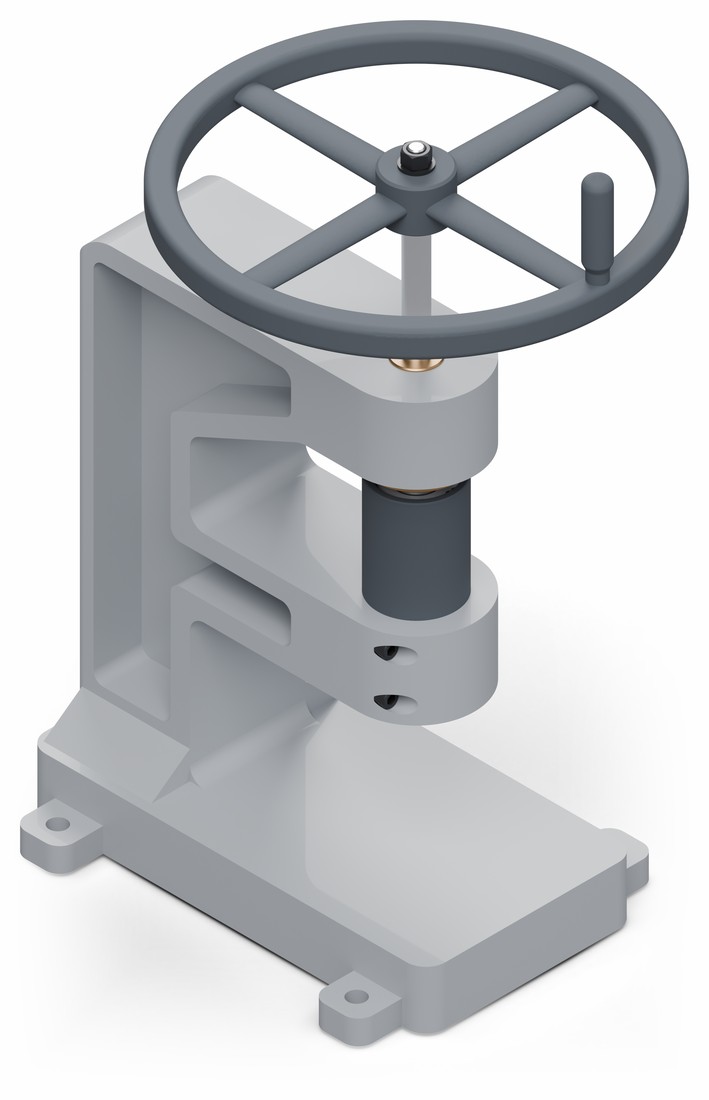}{Hand Screw Press} &
    \design{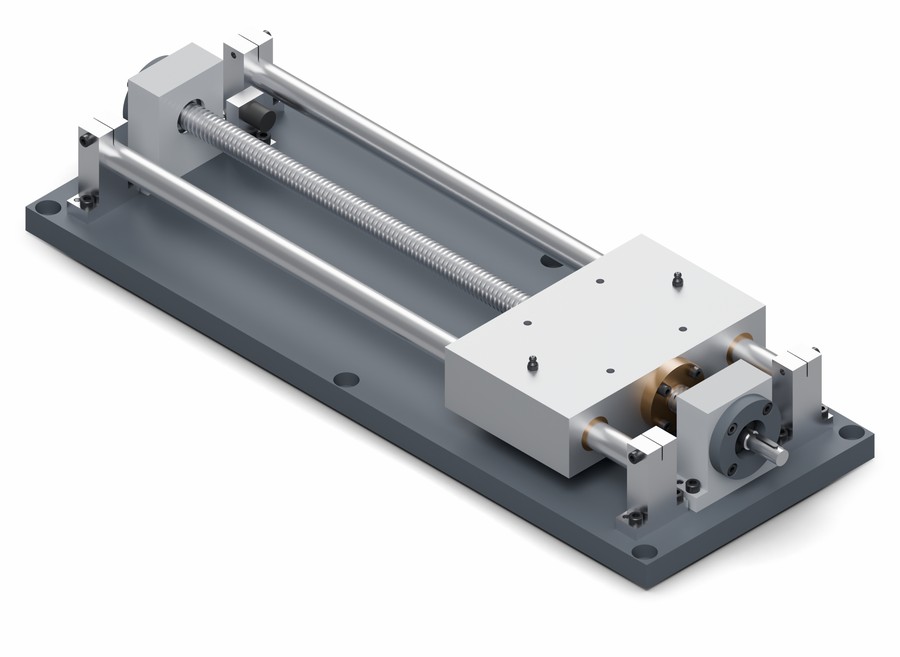}{Linear Axis with Lead Screw} \\[1pt]
    \design{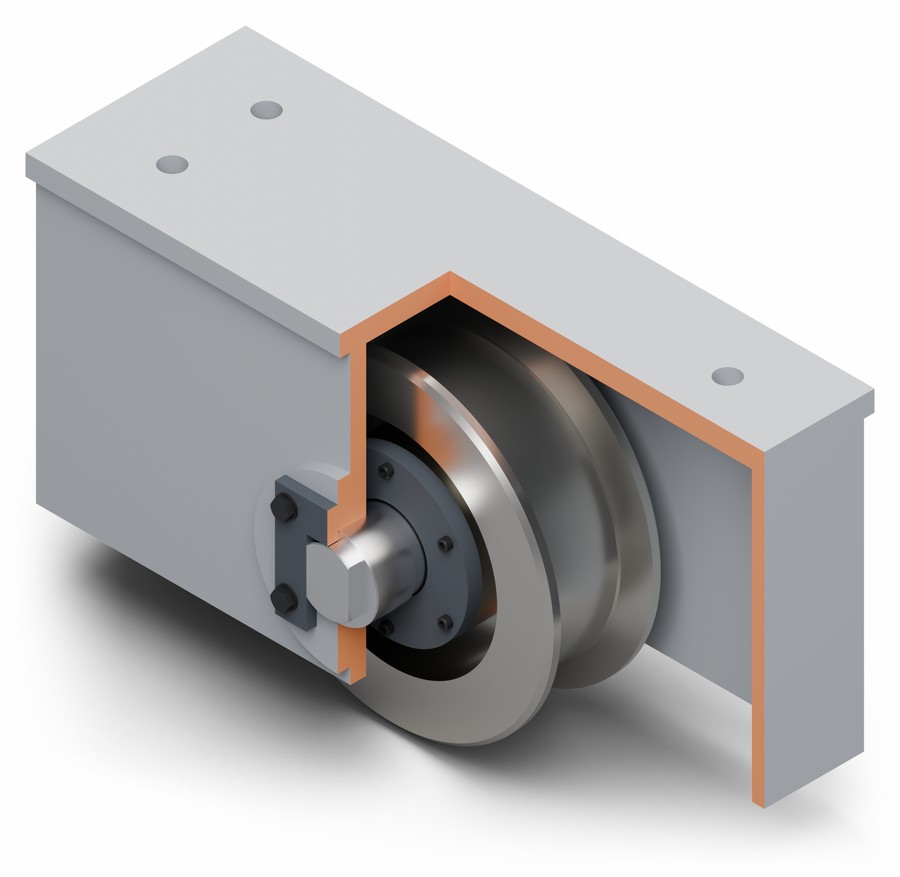}{Crane Travel Wheel in an End Carriage} &
    \design{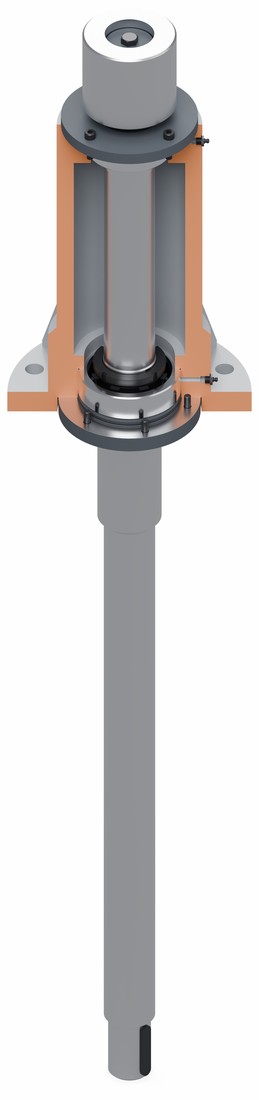}{Agitator Shaft with Bearing Lantern} &
    \design{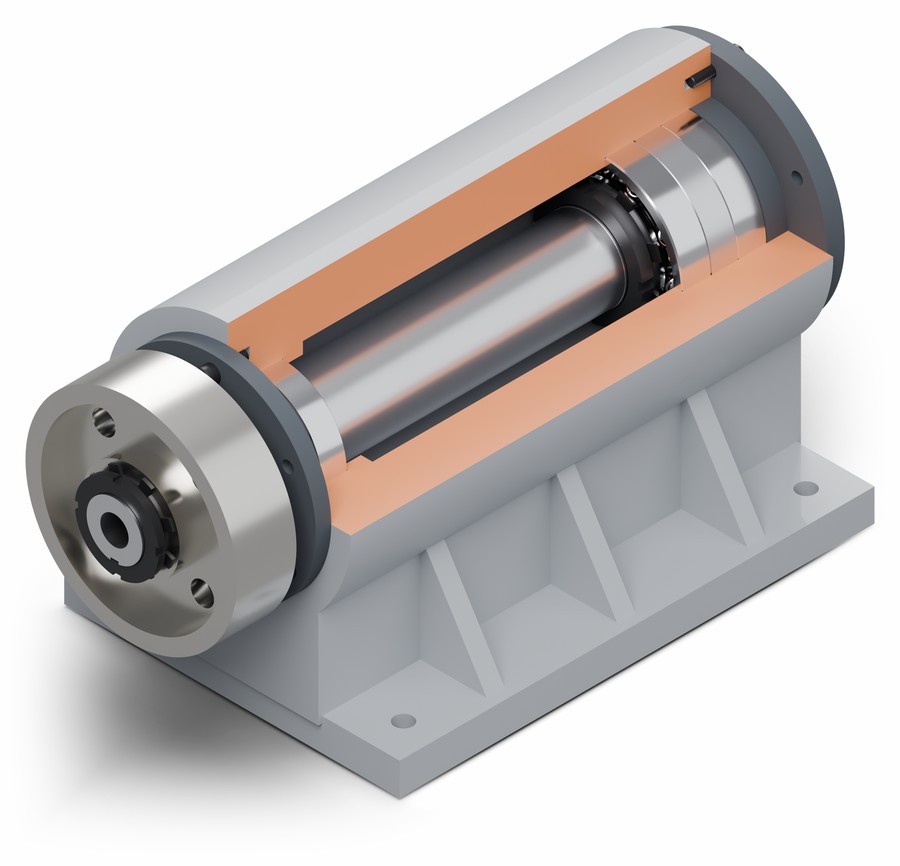}{Machine-Tool Spindle Head} &
    \design{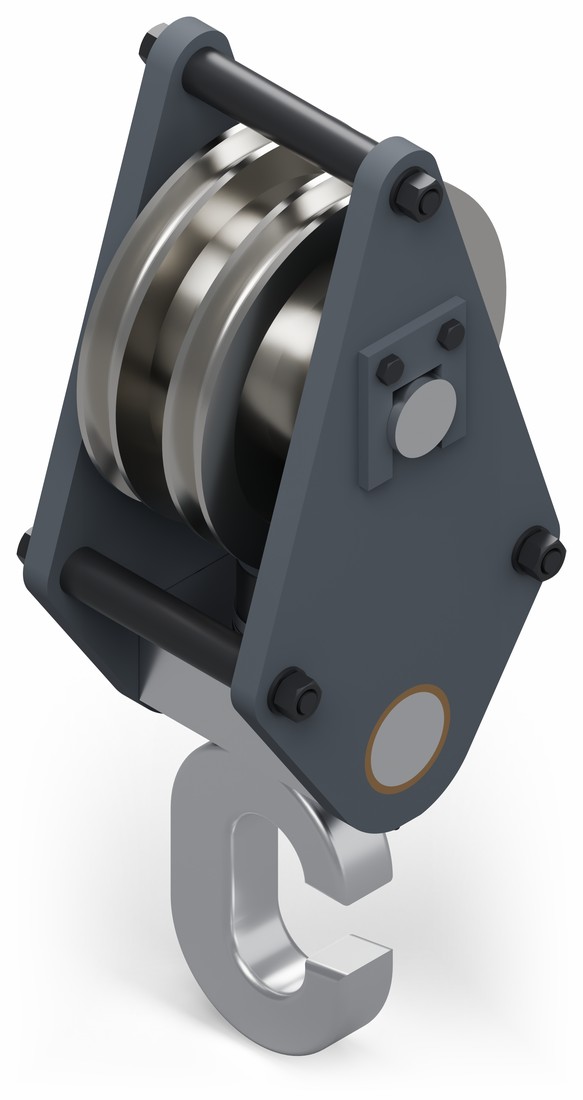}{Bottom Hook Block with Load Hook} \\[1pt]
    \design{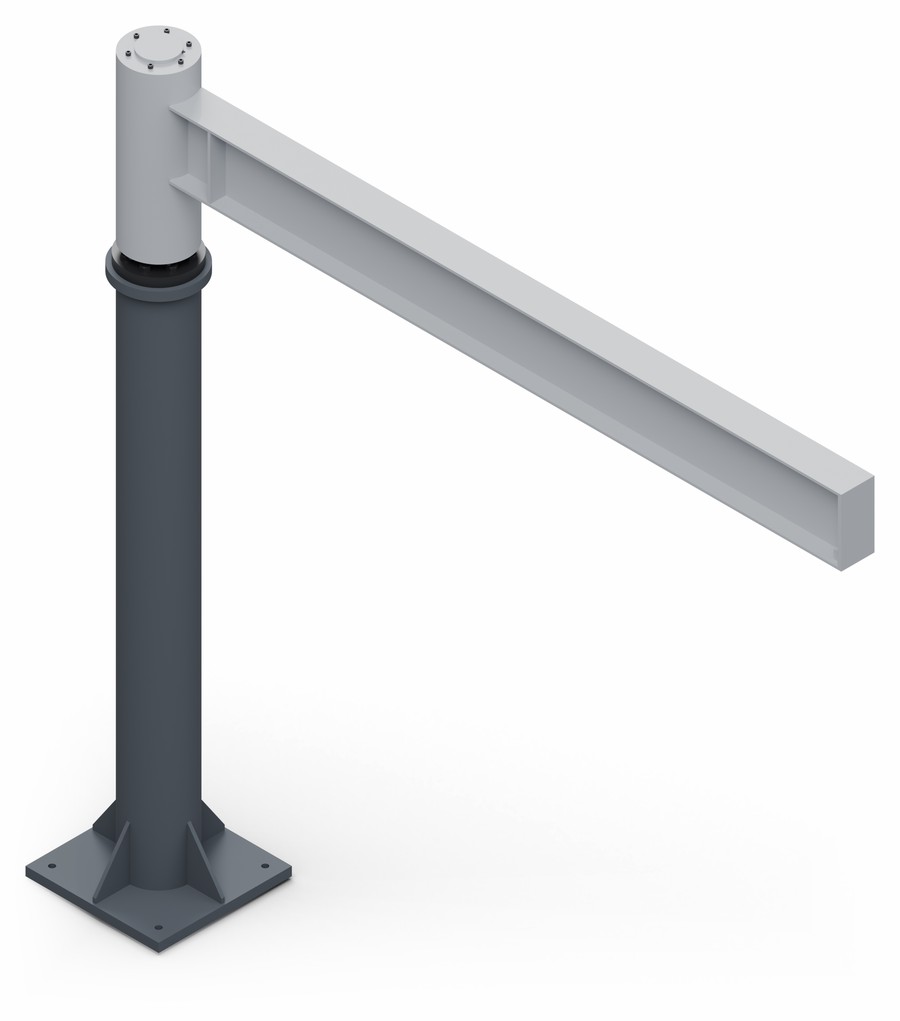}{Slewing Bearing of a Pillar Jib Crane} &
    \design{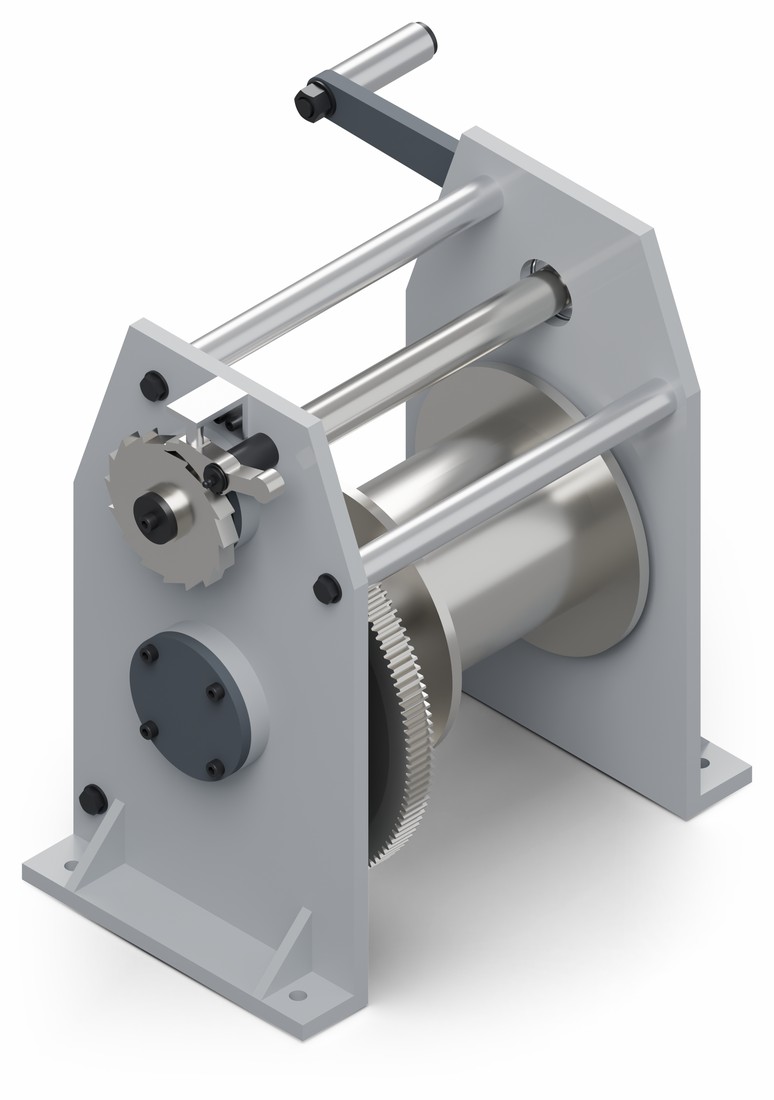}{Hand Rope Winch with Ratchet} &
    \design{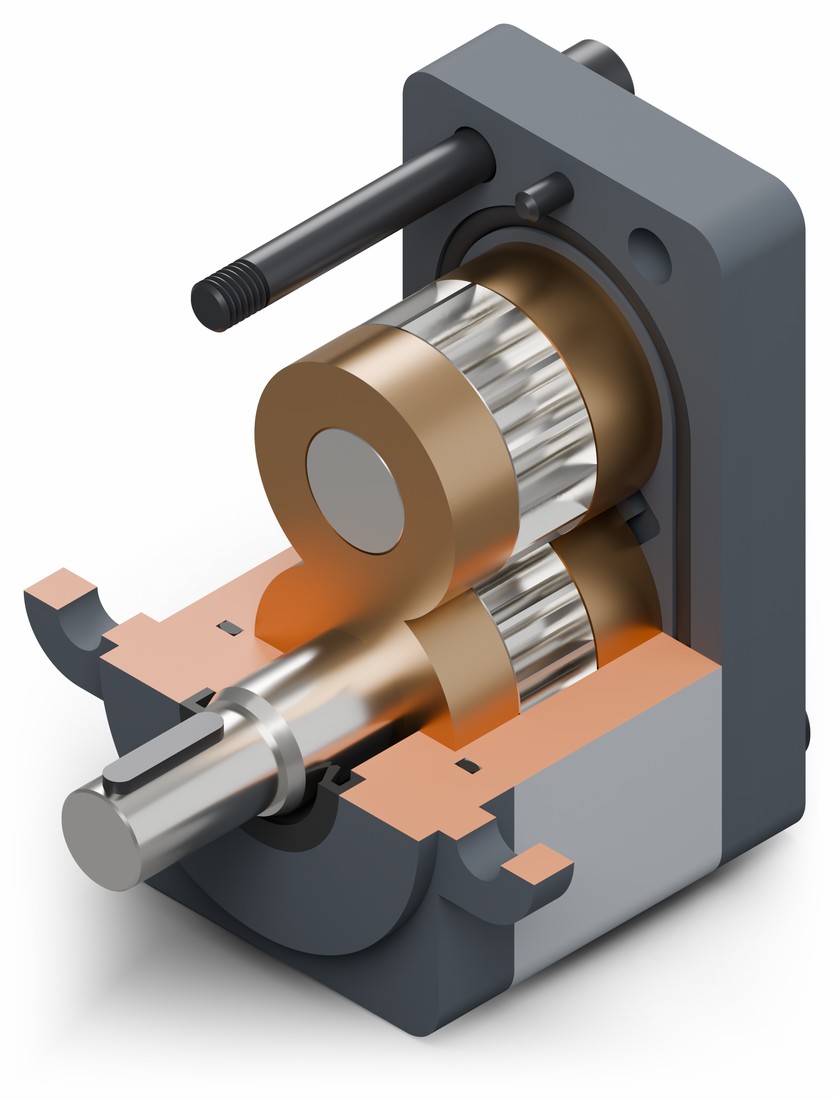}{External Gear Pump for a Hydraulic Power Unit} &
    \design{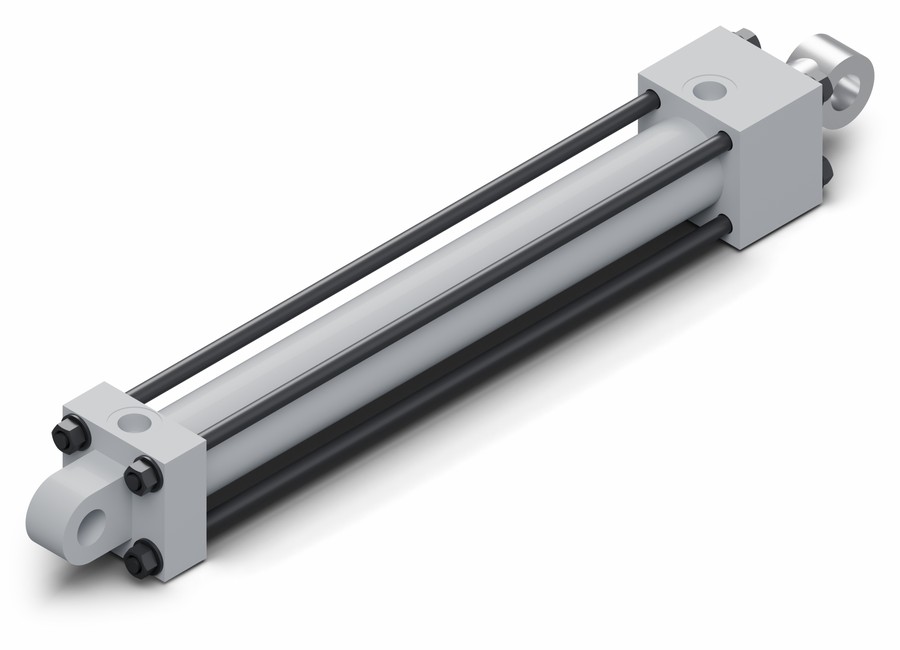}{Hydraulic Cylinder} \\[1pt]
    \design{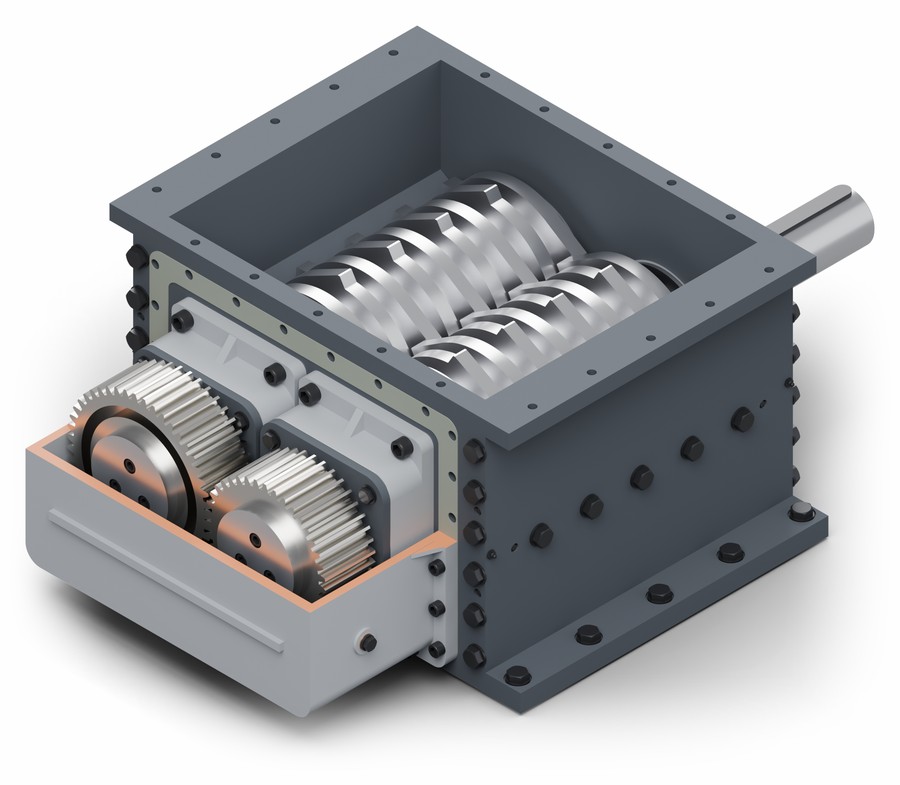}{Twin-Shaft Shredder} &
    \design{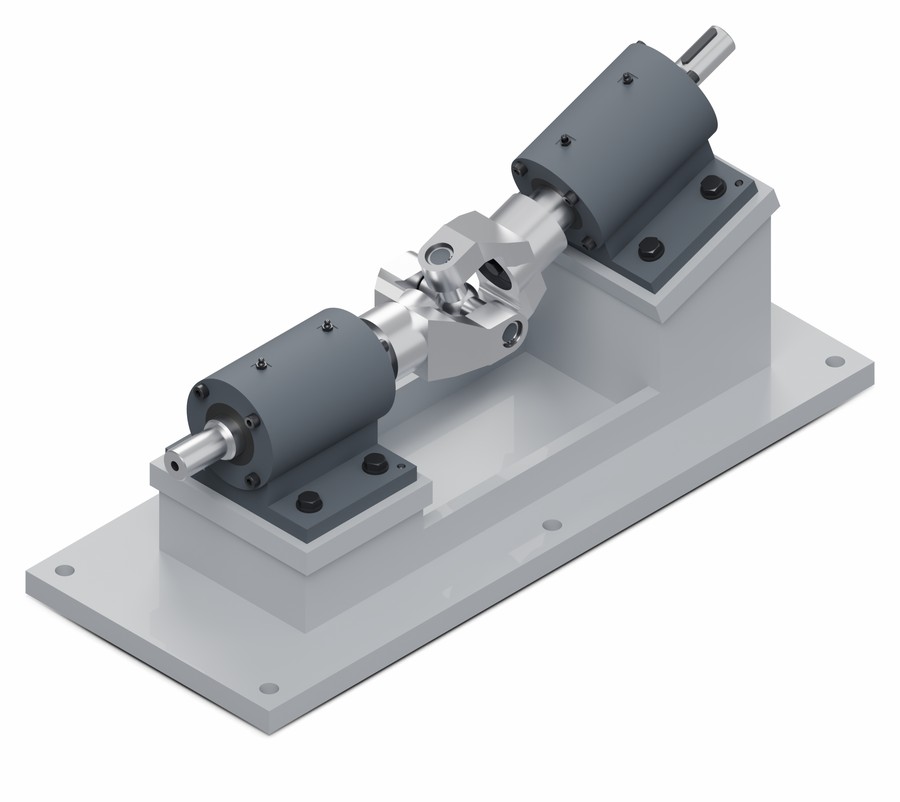}{Single Universal Joint between Two Supported Shafts} &
    \design{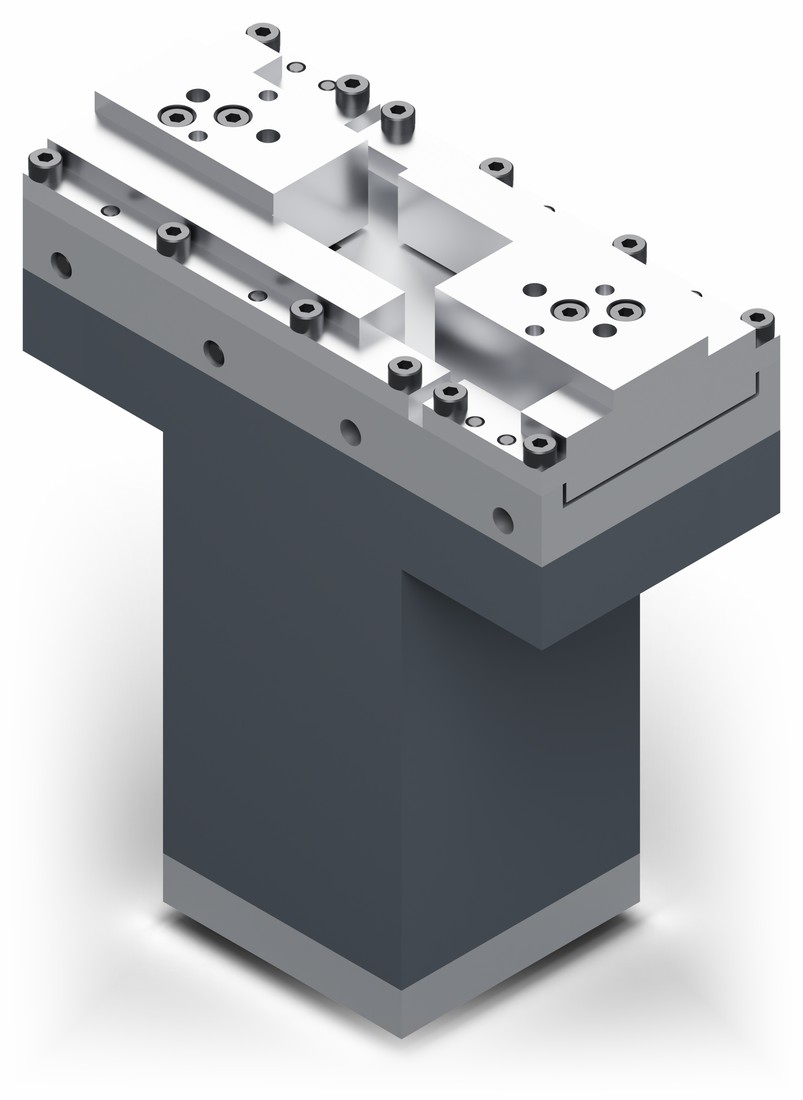}{Electric Parallel Gripper} &
    \design{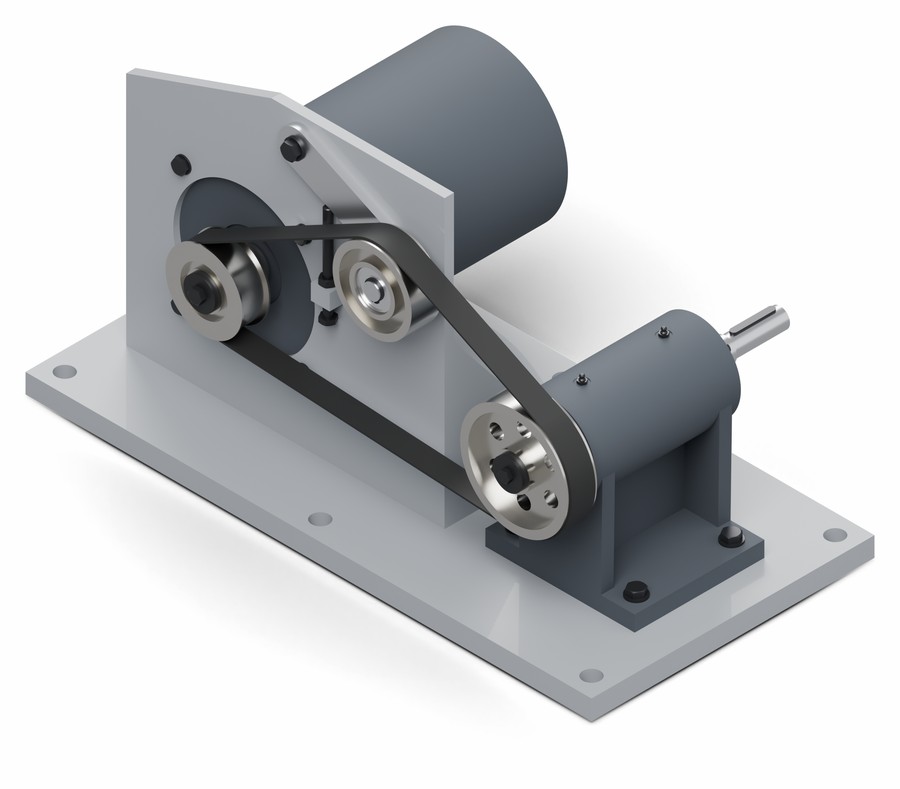}{Toothed Belt Drive of a Fan} \\
  \end{tabular}
  \caption{One design per task, built by the AI agents from the task descriptions of \cref{sec:app_tasks}.}
  \label{fig:app_designs}
\end{figure}

\noindent \Cref{fig:app_designs} shows one design for each of the 20 tasks, all built by Claude Opus 5.5. For the renders, we cut housings open so that the parts inside become visible; orange faces are section cuts. Gears that the agent modeled as plain cylinders are drawn with teeth for a more intuitive depiction, using the gear data specified by the agent in the name.

\section{Validator}
\label{sec:app_validator}
\noindent The validator turns the STEP file into a part graph and runs 44 deterministic checks on it (\cref{sec:validator}). \Cref{sec:app_check_list} lists every check with the requirement it tests and how it measures it, and \cref{sec:app_mutation} reports details about the mutation study from \cref{tab:validator_reliability}.
Each check judges one requirement of machine design. Which checks apply to a task follows from the task's hidden specification file (\cref{tab:app_tasks}). A check can also be not applicable to a particular design, for example the bearing abutment check (B3) for a design without bearings; it then does not count for that run. We state each requirement in principle only so that the benchmark cannot be passed by tuning a design to the validator rather than by designing well.

\subsection{All Validator Checks}
\label{sec:app_check_list}
\Cref{tab:app_checks} lists the 44 checks by the categories of \cref{tab:checks}, with the literature each category is based on.

{%
  \setlength{\tabcolsep}{4pt}\renewcommand{\arraystretch}{1.12}%
  \newcommand{\checkscaption}{\caption{All 44 validator checks, grouped by the categories of \cref{tab:checks} with the literature each category is based on. Code: the check code used in \cref{tab:app_tasks,tab:app_results_check}. Requirement: what a design must satisfy to pass, and why. Method: how the validator measures it, in principle.}\label{tab:app_checks}}%
  \begin{longtable}{@{}l >{\raggedright\arraybackslash}p{3.3cm} >{\raggedright\arraybackslash}p{8.3cm} >{\raggedright\arraybackslash}p{3.9cm}@{}}
  \toprule
  \textbf{Code} & \textbf{Check} & \textbf{Requirement} & \textbf{Method} \\
  \midrule
  \endfirsthead
  \toprule
  \textbf{Code} & \textbf{Check} & \textbf{Requirement} & \textbf{Method} \\
  \midrule
  \endhead
  \midrule
  \multicolumn{4}{r@{}}{\footnotesize\textit{continued on the next page}} \\
  \endfoot
  \bottomrule
  \checkscaption \\
  \endlastfoot
  \checkclass{FUNCTION}
  \checkcat{Model integrity}{requicha1980,iso10303_42}
  A1  & Valid solids & The file is in millimeters, and every body is a valid, closed solid with positive volume. Every other check measures on these solids. & solid validity test per body \\
  A2  & Body names & Every body carries a position number and a name, so that its parts can be matched to the parts list and to the positions of the task. & name pattern \\
  A3  & Parts list complete & Every part the task lists is present, in its quantity and, for standard parts, with its designation. Added parts are allowed. & names against the task's parts list \\
  A4  & No interference & No two bodies share volume. Overlaps of the simplified gear bodies in a mesh, of fasteners in their thread, and of O-rings drawn undeformed are listed separately, not counted. & pairwise Boolean intersection \\
  \addlinespace[3pt]
  \checkcat{Layout and parameters}{iso21771,din3971,iso2904,niemann1983_2}
  C1  & Shaft axes & Every shaft lies on the axis the task's coordinate system gives it, with input and output ends outside the housing where the task asks; repeated members such as planets sit in their pattern. & shaft axes from cylindrical faces \\
  C2  & Axis relation of gear stages & The axes of each gear stage stand as its type requires: bevel axes meet at the apex, cylindrical axes are parallel, a worm crosses its wheel at a right angle. & axes of the gear bodies \\
  C3  & Center distances & The axis distance of each parallel-axis and worm stage equals the value the declared gear data gives; otherwise the declared gears could not mesh. & measured axis distance vs.\ gear data \\
  C4  & Tip diameters & Each gear's tip diameter equals the value its declared module, tooth count, and helix angle give. This ties the gear data in the name to the shape. & largest gear radius vs.\ gear data \\
  C5  & Gear ratio & The total ratio of the declared tooth counts matches the ratio the operating data requires. & arithmetic on the gear data \\
  C7  & Planetary conditions & The tooth counts of a planetary stage satisfy the coaxial, assembly, and neighbor conditions, so that the planets fit, mesh, and do not collide. & arithmetic on the gear data \\
  C8  & Belt flanges & A toothed belt is guided by flanges on both sides of at least one pulley, and every flange stays low enough that the belt can still be mounted. & flange diameters at the belt edges \\

  E2  & Bearing arrangement as specified & The bearing types and mounting directions on each shaft form a defined axial arrangement (locating and floating, adjusted, or floating) and, where the task prescribes one, that one. & bearing types and mounting directions vs.\ arrangement rules~\cite{schaefflerHR1} \\
  K1  & Thread data vs.\ geometry & Screw and nut of a screw drive declare the same trapezoidal thread, are drawn to its dimensions, and the nut stays on the thread over the whole stroke. & thread data vs.\ coaxial cylinders over the stroke \\
  K3  & Self-locking & A screw drive the task requires to be self-locking has a friction angle larger than its lead angle, so that the load cannot turn the screw back. & arithmetic on the thread data \\
  \addlinespace[3pt]
  \checkcat{Required motion}{whitney2004}
  D2a & Required motion & With the housing fixed, every motion the task requires exists: each rotor turns about its axis, each mechanism moves in its joint, and every torque-carrying part is tied to its shaft. & screw-theory constraint analysis~\cite{ohwovoriole1981} (\cref{sec:validator}) \\
  C6  & Gear stages engage & The simplified gear bodies of every stage touch or overlap; a gap means the stage transmits nothing. & minimum distance of the gear bodies \\
  K2  & Drive chain of screw drives & With the driving member held, the output cannot move along its stroke, and one turn of the driving member moves the output by the lead. & constraint analysis with a helical joint \\
  G1  & Clearance sweep & Every rotor turns a full revolution without colliding with a stationary part or another rotor. & rotation in steps, collision test \\
  G2  & Shift states & In every shift state, the shifting group collides with nothing, an engaged idler gear is locked to the sleeve, and a disengaged one turns freely. & shifted and turned bodies, collision test \\
  G3  & Stroke sweep & Every linear member travels its whole stroke without collision and is stopped at the stroke ends the task names. & translation in steps or ray casts, collision test \\
  \addlinespace[3pt]
  \checkcat{No unintended motion}{whitney2004,bicchi1995}
  D1  & Nothing floats & Every body touches another, and all bodies form one connected assembly. & connectivity of the contact graph \\
  D2b & No unintended motion & With the housing fixed, no part moves beyond the required motions. A gear that can slide along its shaft or a bearing ring that nothing stops fails. & screw-theory constraint analysis~\cite{ohwovoriole1981} (\cref{sec:validator}) \\
  E3  & Bearing ring fixing & Every bearing ring is held axially as its role in the arrangement requires, and an adjusted arrangement contains an element that sets the play. & chains of axial contacts from each ring \\

  H4  & Layered housing joints & A housing built as a stack of layers is located by at least two dowel pins across every joint and clamped by bolts through all layers. & pins and bolts across the joint faces \\
  \addlinespace[3pt]
  \checkcat{Strength}{iso281,iso76,niemann2019}
  F1  & Bearing life & Every rolling bearing reaches the rating life the task requires under the operating loads. & rating life after ISO~281 from the shaft statics \\
  F2  & Shaft strength & The thinnest load-carrying section of every shaft, between the points where it takes up torque, is at least the diameter the task's pre-dimensioning requires. & smallest section vs.\ required diameter \\
  F4  & Power screw strength and buckling & The core of a power screw carries the axial load and the thread torque, and a compressed screw does not buckle, both with a safety margin. & equivalent stress and buckling safety \\
  F5  & Power screw flank pressure & The nut engages the thread over enough length to keep the flank pressure within what its material bears. & flank pressure from the engaged length \\
  F6  & Static load safety & Bearings that stand still, swing, or turn slowly are not permanently dented by the worst static load case. & static safety after ISO~76 \\
  F7  & Bolted joints under load & What holds a power-screw nut, or the layers of a layered housing, carries the working load: the nut bears on the frame in the load direction, or its screws carry the load in tension. & bearing direction or bolt sizing \\
  \addlinespace[3pt]
  \checkcat{Housing}{niemann2019}
  H1  & Seals at the shaft exits & Every shaft that leaves the housing passes through a seal that touches both the shaft and the housing. & seal contacts at the shaft exits \\
  H2  & Closed oil space & The space around the gears is closed to the outside except through seals and plugs; each chamber of a hydraulic cylinder is tight and reaches the piston. & flood fill on a voxel grid \\
  H3  & Mounting connection & The housing has the mounting face or flange the task asks for, in the given plane, with holes or bolts through it, and the hole pattern or centering spigot where the task gives one. & housing faces and holes in the mounting plane \\

  \checkclass{DESIGN RULES}
  \checkcat{Correct part usage}{schaefflerHR1,niemann2019}
  B1  & Standard part dimensions & Every part named with a catalog designation has that part's catalog dimensions; a bearing named as sealed is drawn with its seals. & measured dimensions vs.\ parts catalog \\
  B2  & Seats of standard parts & Standard parts sit in seats made for them: retaining rings in grooves, keys in keyways, shaft seals on their shaft and in their bore, shaft nuts on their thread, O-rings squeezed as the catalog intends. & seat geometry vs.\ catalog rules \\
  B3  & Bearing abutment heights & Shoulders, spacers, and covers against a bearing ring are high enough to carry it and low enough to clear the other ring and the cage. & abutment diameters vs.\ catalog limits \\
  B4  & Screw connections & Every screw, screw plug, and grease nipple engages its thread deep enough for the material, and holes in clamped parts are standard clearance holes. & thread engagement and hole size along the shank \\
  \addlinespace[3pt]
  \checkcat{No conflicting constraints}{blanding1999,niemann2019}
  D3  & No double fits & No part is located twice in the same direction, axially or radially; with real tolerances, one of the two locations carries nothing or the parts are strained. & graphs of stops and fits \\
  E1  & Statically determinate support & In each axial direction, exactly one bearing carries a shaft's axial load, and no two rotors rub against each other outside a bearing. Two bearings would fight each other under thermal expansion and tolerances; none would let the shaft drift. & statics linear program on the contact model \\
  \addlinespace[3pt]
  \checkcat{Assemblability}{wilson1994,boothroyd2011}
  I1  & Assembly by straight motions & The assembly can be taken apart completely, and so put together, by moving one part or one joined set of parts at a time along a straight line, or by a short lift followed by one. & disassembly search on ray-cast blocking graphs \\
  I2  & Tool space at screws and nuts & Every screw and nut leaves room for a socket or hex key among the parts present when it is fitted, unless the set it joins can be pre-assembled on the bench. & tool envelope vs.\ parts present \\
  I3  & Belt exchange & An endless belt comes off over the free shaft ends without removing parts that must stay in place, such as the motor or a bearing block. & ray casts from the belt toward the open side \\
  \addlinespace[3pt]
  \checkcat{Manufacturability}{niemann2019,boothroyd2011}
  J1  & Castable housing & Cast housing parts have walls thick enough to cast and no large share of thin sections. & wall thickness by ray casts \\
  J2  & Moldable housing & Every cast housing part can be molded in a two-part mold with no more cores than the task allows, and has no closed cavity. & core count per pull direction on a ray-cast raster \\

\end{longtable}
}

\subsection{Mutation Study}
\label{sec:app_mutation}
The mutation study~\cite{jia2011mutation} (\cref{sec:reliability}) breaks the 20 reviewed reference solutions in controlled ways and tests whether the validator catches the defects. Each defect lies inside the requirement of one check (\cref{tab:app_checks}), since a defect that no check targets would be missed by design. We spread the 350 defects over 46 defect types, the 10 categories, and the 20 tasks. Of the 350 defects 159 are scripted meaning we make a reproducible change to the STEP file through an algorithm for example by removing, moving, or resizing a part or by swapping a catalog part. The other 191 are created through agentic modification (Claude Opus 5.5, high effort) based on a written brief and without access to the validator. Before validation, geometric measurements confirm that each mutant changes only the intended parts and by the intended amount (where possible). The validator stays unchanged during the study.

The 150 benign mutants are constructed the same way. We aim to change a design without making it worse: equivalent design variants, cosmetic geometry such as chamfers or ribs, dimensions within their margins, equivalent standard parts, symmetric parts turned into an equivalent position, and the same design written to the file differently. None of them makes a check fail.

\Cref{tab:app_mutation} gives the detailed detection rates on which the results in \cref{sec:reliability} are based.

\begin{center}
  \setlength{\tabcolsep}{6pt}
  \begin{tabular}{@{}l rrrcr@{}}
    \toprule
    & \textbf{Defects} & \textbf{Detected} & \textbf{Rate} & \textbf{95\,\% CI} & \textbf{At the targeted check} \\
    \midrule
    \multicolumn{6}{@{}l}{\textit{\spacedcaps{FUNCTION}}} \\
    Model integrity            & 30 & 30 & 100.0\,\% & [88.6, 100.0] & 30 / 30 \\
    Layout and parameters      & 50 & 50 & 100.0\,\% & [92.9, 100.0] & 50 / 50 \\
    Required motion            & 45 & 44 &  97.8\,\% & [88.4, 99.6] & 43 / 44 \\
    No unintended motion       & 50 & 43 &  86.0\,\% & [73.8, 93.0] & 42 / 43 \\
    Strength                   & 35 & 34 &  97.1\,\% & [85.5, 99.5] & 32 / 34 \\
    Housing                    & 30 & 29 &  96.7\,\% & [83.3, 99.4] & 29 / 29 \\
    \addlinespace[2pt]
    \textit{All function}      & 240 & 230 & 95.8\,\% & [92.5, 97.7] & 226 / 230 \\
    \midrule
    \multicolumn{6}{@{}l}{\textit{\spacedcaps{DESIGN RULES}}} \\
    Correct part usage         & 40 & 37 &  92.5\,\% & [80.1, 97.4] & 36 / 37 \\
    No conflicting constraints & 25 & 20 &  80.0\,\% & [60.9, 91.1] & 20 / 20 \\
    Assemblability             & 30 & 29 &  96.7\,\% & [83.3, 99.4] & 29 / 29 \\
    Manufacturability          & 15 & 12 &  80.0\,\% & [54.8, 93.0] & 12 / 12 \\
    \addlinespace[2pt]
    \textit{All design rules}  & 110 & 98 & 89.1\,\% & [81.9, 93.6] & 97 / 98 \\
    \midrule
    Scripted defects           & 159 & 151 & 95.0\,\% & [90.4, 97.4] & 150 / 151 \\
    Agent defects              & 191 & 177 & 92.7\,\% & [88.1, 95.6] & 173 / 177 \\
    \textbf{All defects}       & \textbf{350} & \textbf{328} & \textbf{93.7\,\%} & \textbf{[90.7, 95.8]} & \textbf{323 / 328} \\
    \midrule
    Benign mutants (false alarms) & 150 & 0 & 0.0\,\% & [0.0, 2.5] & -- \\
    \bottomrule
  \end{tabular}
  \captionof{table}{Mutation study results: our validator detects artificially introduced defects during our mutation study in 93.7\,\% of the cases. Detected: at least one check fails that passed on the reference. 95\,\% CI: Wilson interval~\cite{wilson1927} of the rate. At the targeted check: of the detected defects, those for which a check the defect targets fails; the others are caught by another check through a side effect of the change.}
  \label{tab:app_mutation}
\end{center}

\newcommand{\taskgroup}[1]{\multicolumn{3}{l}{\textit{#1}} \\*}
\newcommand{\taskrule}{\arrayrulecolor{black!25}\specialrule{0.3pt}{0pt}{0pt}\arrayrulecolor{black}}
\section{Design Tasks}
\label{sec:app_tasks}
\noindent\bench contains 20 design tasks of nine mechanism types; \Cref{tab:app_tasks} describes each task and lists the validator checks that apply to it. The complete task briefs are linked on the project page (\projecturl).
Fifteen checks apply to every task: valid solids (A1), body names (A2), parts list complete (A3), no interference (A4), standard part dimensions (B1), seats of standard parts (B2), screw connections (B4), shaft axes (C1), nothing floats (D1), required motion (D2a), no unintended motion (D2b), no double fits (D3), clearance sweep (G1), assembly by straight motions (I1), and tool space at screws and nuts (I2).

{%
  \setlength{\tabcolsep}{5pt}\renewcommand{\arraystretch}{1.22}%
  \setlength{\aboverulesep}{0pt}\setlength{\belowrulesep}{0pt}%
  \newcommand{\taskscaption}{\caption{The 20 design tasks of \bench, grouped by mechanism type. Description: what the machine does. Task-specific checks: the validator checks that apply to the task in addition to the fifteen checks that apply to every task. Check codes as in \cref{tab:app_checks}.}\label{tab:app_tasks}}%
  \begin{longtable}{>{\raggedright\arraybackslash}p{4.1cm} >{\raggedright\arraybackslash}p{\dimexpr\textwidth-8.7cm-6\tabcolsep\relax} >{\raggedright\arraybackslash}p{4.6cm}}
    \toprule
    \textbf{Task} & \textbf{Description} & \textbf{Task-specific checks} \\
    \midrule
    \endfirsthead
    \toprule
    \textbf{Task} & \textbf{Description} & \textbf{Task-specific checks} \\
    \midrule
    \endhead
    \midrule
    \multicolumn{3}{r}{\footnotesize\textit{continued on the next page}} \\
    \endfoot
    \bottomrule
    \taskscaption \\
    \endlastfoot

    \taskgroup{Drive assemblies}
    Coaxial Helical Gearbox & Two-stage gearbox that reduces the motor speed 16-fold, with input and output shaft on one common axis. & B3, C2, C3, C4, C5, C6, E1, E2, E3, F1, F2, H1, H2, H3, J1, J2 \\
    \taskrule
    Helical-Worm Gearbox for a Gate Drive & Gearbox with a helical and a worm stage that drives a sliding gate and holds it at standstill on its own. & B3, C2, C3, C4, C5, C6, E1, E2, E3, F1, F2, H1, H2, H3, J1, J2 \\
    \taskrule
    Two-Stage Planetary Slewing Drive & Two-stage planetary gearbox that turns a slewing ring with 4000\,Nm through a pinion on its output shaft. & B3, C2, C3, C4, C5, C6, C7, E1, E2, E3, F1, F2, H1, H2, H3, J1, J2 \\
    \taskrule
    Two-Speed Countershaft Gearbox & Two-speed gearbox of a machine-tool drive; a sliding sleeve moved by a shift fork selects first gear, neutral, or second gear. & B3, C2, C3, C4, C6, E1, E2, E3, F1, F2, G2, H1, H2, H3, J1, J2 \\
    \taskrule
    Bevel Differential Axle Drive & Vehicle axle drive: a bevel gear pair turns the drive by $90^\circ$, and a differential splits the torque between two half-shafts. & B3, C2, C4, C5, C6, E1, E2, E3, F1, F2, H1, H2, H3, J1, J2 \\
    \midrule
    \taskgroup{Screw and linear drives}
    Machine Vise & A crank turns a lead screw that moves the movable jaw and clamps a workpiece with 20\,kN. & B3, E1, E2, E3, F4, F5, F6, G3, H3, J1, J2, K1, K2, K3 \\
    \taskrule
    Hand Screw Press & A handwheel turns a screw in a fixed nut, which pushes a ram with 30\,kN. & B3, F4, F5, F7, G3, H3, J1, J2, K1, K2, K3 \\
    \taskrule
    Linear Axis with Lead Screw & A motor-driven lead screw moves a carriage that slides on two guide shafts over 300\,mm. & B3, E1, E2, E3, F1, F2, F4, F5, G3, H3, K1, K2 \\
    \midrule
    \taskgroup{Bearing arrangements}
    Crane Travel Wheel in an End Carriage & Crane wheel running on two bearings on a fixed axle between the side walls of a crane carriage. & B3, E1, E2, E3, F1, H3 \\
    \taskrule
    Agitator Shaft with Bearing Lantern & Vertical stirrer shaft carried in a bearing housing that is bolted onto a vessel. & B3, E1, E2, E3, F1, F2, H1, H3, J1, J2 \\
    \taskrule
    Machine-Tool Spindle Head & Main spindle of a milling machine, driven by a belt pulley and running without play in a housing. & B3, E1, E2, E3, F1, F2, H1, H3, J1, J2 \\
    \midrule
    \taskgroup{Hoisting and conveying}
    Bottom Hook Block with Load Hook & Hook block of a crane for 50\,kN: two rope sheaves turn on a fixed axle, and the load hook can turn under load. & B3, E2, E3, F1, F6 \\
    \taskrule
    Slewing Bearing of a Pillar Jib Crane & Pivot of a jib crane: the jib swings by hand through $360^\circ$ on two bearing locations on top of a pillar. & B3, E1, E2, E3, F6, H3 \\
    \taskrule
    Hand Rope Winch with Ratchet & A crank drives a rope drum through a gear pair; a ratchet holds the load when the crank is released. & B3, C2, C3, C4, C5, C6, E1, E2, E3, F2, F6, H3 \\
    \midrule
    \taskgroup{Fluid power}
    External Gear Pump for a Hydraulic Power Unit & Pump that delivers oil at 180\,bar with two meshing gears in a housing of three bolted layers. & C2, C5, C6, E1, F1, F2, F7, H1, H2, H3, H4, J1, J2 \\
    \taskrule
    Hydraulic Cylinder & Oil pressure pushes and pulls a piston rod over a 400\,mm stroke. & G3, H1, H2 \\
    \midrule
    \taskgroup{Process machines}
    Twin-Shaft Shredder & Two shafts with interleaved cutter discs turn against each other, coupled by a gear pair. & B3, C2, C3, C4, C5, C6, E1, E2, E3, F1, F2, H1, H2, H3, J1, J2 \\
    \midrule
    \taskgroup{Couplings and joints}
    Single Universal Joint between Two Supported Shafts & Joint that transmits torque between two shafts meeting at $20^\circ$, both carried in bearing housings on a base frame. & B3, E1, E2, E3, F1, F2, F6, H1, H3 \\
    \midrule
    \taskgroup{Robotics}
    Electric Parallel Gripper & Robot gripper: a pinion moves two jaws symmetrically through two racks, 20\,mm each. & B3, C4, E1, E2, E3, F2, F6, G3, H3 \\
    \midrule
    \taskgroup{Traction drives}
    Toothed Belt Drive of a Fan & A motor drives a fan shaft through a toothed belt, tensioned by an adjustable idler. & B3, C8, E1, E2, E3, F1, F2, H1, H3, I3, J1, J2 \\
\end{longtable}
}

\section{Prompt Variations}
\label{sec:app_prompts}
\noindent Every run receives one opening message and no follow-up. The configurations of \cref{sec:ablation} differ only in the text added to this message, in the tools the agent can call, and in the reasoning effort; \cref{tab:app_configs} lists only these differences. Everything else is the same in every run and described below.

The opening message joins its texts in a fixed order. A role line asks the agent to first research how expert engineers approach the design. A primer explains the tools, the parts catalog, the hand-in, and the coordinate convention, with a short build123d example. The task follows. The checklist configurations add the checklist right after the task, and the plan-log configuration adds a request for a construction plan and a check log after the checklist. A note on web access and ``Start now.'' close the message. In addition, our tool server contributes one paragraph to the harness's own instructions: Claude Code and OpenCode add it to their system prompt, Codex to its developer message. All prompt texts are part of the code linked on the project page.

Every configuration offers four base tools: reading and writing files in the workspace, running Python in a sandbox, and rendering the assembly from any direction. The tool configurations add six geometric queries. Every run can search the web and read web pages. To keep the tasks unseen, no tool description, hint, or shared prompt text uses an example, a part name, or a position number from a benchmark task; the primer example is a neutral stepped shaft with a bearing.

\begin{center}
  \setlength{\tabcolsep}{5pt}
  \begin{tabular}{@{}l cccccc@{}}
    \toprule
    & \multicolumn{2}{c}{\textbf{Baseline}} & & & \textbf{Checklist} & \textbf{Plan} \\
    \cmidrule(lr){2-3}
    \textbf{Varied component} & \textbf{medium} & \textbf{high} & \textbf{Checklist} & \textbf{Tools} & \textbf{+ tools} & \textbf{log} \\
    \midrule
    Reasoning effort                     & medium & high   & high   & high   & high   & high   \\
    Checklist                            & \xmark & \xmark & \cmark & \xmark & \cmark & \cmark \\
    Geometric queries (6 tools)          & \xmark & \xmark & \xmark & \cmark & \cmark & \cmark \\
    Plan and check log                   & \xmark & \xmark & \xmark & \xmark & \xmark & \cmark \\
    \bottomrule
  \end{tabular}
  \captionof{table}{We ablate different prompt variations to investigate the agents' performance drop in engineering design rules. The table shows the differences in prompt, tool, and effort configurations used in \cref{sec:ablation}. \cmark/\xmark: the configuration receives this information or not.}
  \label{tab:app_configs}
\end{center}

\newcommand{\resultscaption}{}
\section{Detailed Results}
\label{sec:app_results}
\noindent This section lists the numbers behind \cref{tab:baseline,fig:spider} for the two ablation agents: the category results of every configuration with confidence intervals and $p$-values (\cref{sec:app_results_configs}), the pass rate of every check (\cref{sec:app_results_check}), and token use, cost, run time, and tool use (\cref{sec:app_results_cost}). All numbers use the runs, scoring, and statistics of \cref{sec:setup}: a run passes a category if it passes every check of the category that applies to its design, and a configuration's score is the mean over tasks of the share of passing runs. The configurations are those of \cref{tab:app_configs}. The plan-log configuration is the one of \cref{tab:check_confusion}: checklist + tools, plus a construction plan and a check log. It has two runs per task (40 per model); all other configurations have five (100 per model).
\clearpage
\subsection{All Configurations}
\label{sec:app_results_configs}
\Cref{tab:app_results_configs} gives the category results of every configuration with confidence intervals and $p$-values revealing the impact of configuration changes on check categories.

{%
\setlength{\tabcolsep}{3.5pt}
\renewcommand{\resultscaption}{\caption{Category results of all configurations. We see that configurations containing the checklist have more significant improvements than any other configuration. Cell: mean over tasks of the share of runs (\%) that pass every check of the category, with the 95\,\% bootstrap confidence interval~\cite{efron1993bootstrap,miller2024errorbars} over the task means in brackets (\cref{sec:setup}). $p$: exact two-sided sign-flip permutation test~\cite{good2005permutation} on the paired task differences against a reference configuration; bold: $p<0.05$. References: Baseline high against Baseline medium; Checklist, Tools, and Checklist + tools against Baseline high; Plan log against Checklist + tools.}\label{tab:app_results_configs}}
\begin{longtable}{@{}>{\raggedright\arraybackslash}p{2.6cm} c c c c c c@{}}
\toprule
 & \begin{tabular}[b]{@{}c@{}}\textbf{Baseline}\\\textbf{medium}\end{tabular} & \begin{tabular}[b]{@{}c@{}}\textbf{Baseline}\\\textbf{high}\end{tabular} & \textbf{Checklist} & \textbf{Tools} & \begin{tabular}[b]{@{}c@{}}\textbf{Checklist}\\\textbf{+ tools}\end{tabular} & \begin{tabular}[b]{@{}c@{}}\textbf{Plan}\\\textbf{log}\end{tabular} \\
\midrule
\endfirsthead
\toprule
 & \begin{tabular}[b]{@{}c@{}}\textbf{Baseline}\\\textbf{medium}\end{tabular} & \begin{tabular}[b]{@{}c@{}}\textbf{Baseline}\\\textbf{high}\end{tabular} & \textbf{Checklist} & \textbf{Tools} & \begin{tabular}[b]{@{}c@{}}\textbf{Checklist}\\\textbf{+ tools}\end{tabular} & \begin{tabular}[b]{@{}c@{}}\textbf{Plan}\\\textbf{log}\end{tabular} \\
\midrule
\endhead
\midrule
\multicolumn{7}{r@{}}{\footnotesize\textit{continued on the next page}} \\
\endfoot
\bottomrule
\resultscaption \\
\endlastfoot
\multicolumn{7}{@{}l}{\textbf{Claude Opus 5.5}} \\*
\multirow[t]{2}{=}{Model integrity} & 86.0 [79, 92] & 87.0 [79, 94] & 93.0 [87, 98] & 94.0 [89, 98] & 97.0 [91, 100] & 92.5 [80, 100] \\*
 &  & {\textit{p} = 1.00} & {\textit{p} = 0.18} & {\textit{p} = 0.09} & {\bfseries\boldmath\textit{p} = 0.008} & {\textit{p} = 0.50} \\[1pt]
\multirow[t]{2}{=}{Layout and parameters} & 98.0 [94, 100] & 100.0 [100, 100] & 95.0 [90, 99] & 98.0 [95, 100] & 99.0 [97, 100] & 97.5 [92, 100] \\*
 &  & {\textit{p} = 1.00} & {\textit{p} = 0.12} & {\textit{p} = 0.50} & {\textit{p} = 1.00} & {\textit{p} = 1.00} \\[1pt]
\multirow[t]{2}{=}{Required motion} & 92.0 [84, 99] & 93.0 [86, 98] & 95.0 [91, 98] & 93.0 [84, 100] & 95.0 [90, 99] & 97.5 [92, 100] \\*
 &  & {\textit{p} = 1.00} & {\textit{p} = 0.75} & {\textit{p} = 1.00} & {\textit{p} = 0.83} & {\textit{p} = 0.56} \\[1pt]
\multirow[t]{2}{=}{No unintended motion} & 60.0 [45, 74] & 77.0 [64, 89] & 81.0 [69, 91] & 74.0 [61, 87] & 87.0 [75, 96] & 80.0 [65, 92] \\*
 &  & {\bfseries\boldmath\textit{p} = 0.03} & {\textit{p} = 0.62} & {\textit{p} = 0.78} & {\textit{p} = 0.14} & {\textit{p} = 0.40} \\[1pt]
\multirow[t]{2}{=}{Strength} & 90.5 [79, 99] & 97.9 [95, 100] & 96.8 [94, 100] & 95.8 [87, 100] & 93.7 [88, 98] & 100.0 [100, 100] \\*
 &  & {\textit{p} = 0.12} & {\textit{p} = 1.00} & {\textit{p} = 1.00} & {\textit{p} = 0.12} & {\textit{p} = 0.06} \\[1pt]
\multirow[t]{2}{=}{Housing} & 91.6 [80, 100] & 88.4 [80, 96] & 93.7 [88, 98] & 93.7 [88, 98] & 94.7 [89, 99] & 100.0 [100, 100] \\*
 &  & {\textit{p} = 0.62} & {\textit{p} = 0.28} & {\textit{p} = 0.31} & {\textit{p} = 0.06} & {\textit{p} = 0.12} \\[1pt]
\addlinespace[4pt]
\multirow[t]{2}{=}{Correct part usage} & 39.0 [23, 55] & 53.0 [37, 69] & 75.0 [63, 86] & 54.0 [40, 68] & 85.0 [75, 94] & 75.0 [60, 90] \\*
 &  & {\bfseries\boldmath\textit{p} = 0.008} & {\bfseries\boldmath\textit{p} = 0.010} & {\textit{p} = 1.00} & {\bfseries\boldmath\textit{p} $<$0.001} & {\textit{p} = 0.31} \\[1pt]
\multirow[t]{2}{=}{No conflicting constraints} & 30.0 [17, 45] & 28.0 [15, 42] & 60.0 [46, 74] & 31.0 [17, 47] & 74.0 [63, 85] & 70.0 [52, 85] \\*
 &  & {\textit{p} = 0.86} & {\bfseries\boldmath\textit{p} $<$0.001} & {\textit{p} = 0.72} & {\bfseries\boldmath\textit{p} $<$0.001} & {\textit{p} = 0.52} \\[1pt]
\multirow[t]{2}{=}{Assemblability} & 37.0 [22, 53] & 40.0 [25, 56] & 73.0 [58, 86] & 45.0 [30, 60] & 72.0 [63, 81] & 80.0 [68, 92] \\*
 &  & {\textit{p} = 0.75} & {\bfseries\boldmath\textit{p} = 0.002} & {\textit{p} = 0.47} & {\bfseries\boldmath\textit{p} $<$0.001} & {\textit{p} = 0.17} \\[1pt]
\multirow[t]{2}{=}{Manufacturability} & 56.7 [37, 75] & 48.3 [28, 68] & 83.3 [73, 92] & 61.7 [43, 80] & 83.3 [68, 95] & 83.3 [71, 96] \\*
 &  & {\textit{p} = 0.34} & {\bfseries\boldmath\textit{p} = 0.008} & {\textit{p} = 0.05} & {\bfseries\boldmath\textit{p} = 0.008} & {\textit{p} = 1.00} \\[1pt]
\addlinespace[4pt]
\multirow[t]{2}{=}{Fully valid runs} & 4.0 [1, 8] & 8.0 [2, 16] & 26.0 [15, 38] & 9.0 [0, 20] & 31.0 [20, 42] & 30.0 [15, 48] \\*
 &  & {\textit{p} = 0.25} & {\bfseries\boldmath\textit{p} = 0.02} & {\textit{p} = 1.00} & {\bfseries\boldmath\textit{p} $<$0.001} & {\textit{p} = 0.95} \\[1pt]
\multirow[t]{2}{=}{Checks passed per run} & 86.0 [83, 89] & 88.4 [85, 91] & 94.0 [92, 96] & 89.5 [87, 92] & 95.5 [94, 97] & 95.0 [93, 97] \\*
 &  & {\bfseries\boldmath\textit{p} = 0.01} & {\bfseries\boldmath\textit{p} $<$0.001} & {\textit{p} = 0.20} & {\bfseries\boldmath\textit{p} $<$0.001} & {\textit{p} = 0.59} \\[1pt]
\addlinespace[2pt]
Runs & 100 & 100 & 100 & 100 & 100 & 40 \\
\midrule
\multicolumn{7}{@{}l}{\textbf{GPT-6 Astra}} \\*
\multirow[t]{2}{=}{Model integrity} & 84.0 [76, 91] & 95.0 [89, 100] & 97.0 [94, 100] & 96.0 [91, 100] & 98.0 [94, 100] & 95.0 [88, 100] \\*
 &  & {\bfseries\boldmath\textit{p} = 0.03} & {\textit{p} = 0.75} & {\textit{p} = 1.00} & {\textit{p} = 0.50} & {\textit{p} = 0.50} \\[1pt]
\multirow[t]{2}{=}{Layout and parameters} & 85.0 [70, 98] & 89.0 [76, 99] & 76.0 [60, 91] & 86.0 [74, 96] & 79.0 [63, 93] & 82.5 [68, 95] \\*
 &  & {\textit{p} = 0.50} & {\bfseries\boldmath\textit{p} = 0.03} & {\textit{p} = 0.38} & {\textit{p} = 0.12} & {\textit{p} = 0.50} \\[1pt]
\multirow[t]{2}{=}{Required motion} & 94.0 [88, 99] & 96.0 [89, 100] & 96.0 [92, 99] & 97.0 [94, 100] & 98.0 [95, 100] & 97.5 [92, 100] \\*
 &  & {\textit{p} = 0.75} & {\textit{p} = 1.00} & {\textit{p} = 1.00} & {\textit{p} = 0.88} & {\textit{p} = 1.00} \\[1pt]
\multirow[t]{2}{=}{No unintended motion} & 52.0 [36, 68] & 61.0 [47, 74] & 67.0 [54, 79] & 63.0 [49, 76] & 71.0 [56, 84] & 55.0 [38, 72] \\*
 &  & {\textit{p} = 0.23} & {\textit{p} = 0.51} & {\textit{p} = 0.82} & {\textit{p} = 0.30} & {\bfseries\boldmath\textit{p} = 0.04} \\[1pt]
\multirow[t]{2}{=}{Strength} & 98.9 [97, 100] & 98.9 [97, 100] & 100.0 [100, 100] & 98.9 [97, 100] & 98.9 [97, 100] & 97.4 [92, 100] \\*
 &  & {\textit{p} = 1.00} & {\textit{p} = 1.00} & {\textit{p} = 1.00} & {\textit{p} = 1.00} & {\textit{p} = 1.00} \\[1pt]
\multirow[t]{2}{=}{Housing} & 87.4 [76, 96] & 90.5 [82, 98] & 89.5 [81, 97] & 90.5 [84, 96] & 90.5 [82, 97] & 84.2 [68, 97] \\*
 &  & {\textit{p} = 0.50} & {\textit{p} = 1.00} & {\textit{p} = 1.00} & {\textit{p} = 1.00} & {\textit{p} = 0.44} \\[1pt]
\addlinespace[4pt]
\multirow[t]{2}{=}{Correct part usage} & 34.0 [20, 49] & 42.0 [29, 55] & 67.0 [54, 79] & 40.0 [27, 53] & 61.0 [44, 77] & 62.5 [50, 75] \\*
 &  & {\textit{p} = 0.25} & {\bfseries\boldmath\textit{p} $<$0.001} & {\textit{p} = 0.85} & {\bfseries\boldmath\textit{p} = 0.03} & {\textit{p} = 0.91} \\[1pt]
\multirow[t]{2}{=}{No conflicting constraints} & 18.0 [6, 33] & 14.0 [4, 26] & 23.0 [10, 37] & 16.0 [5, 30] & 21.0 [10, 34] & 22.5 [10, 38] \\*
 &  & {\textit{p} = 0.62} & {\textit{p} = 0.14} & {\textit{p} = 0.84} & {\textit{p} = 0.17} & {\textit{p} = 0.90} \\[1pt]
\multirow[t]{2}{=}{Assemblability} & 23.0 [12, 36] & 19.0 [8, 31] & 29.0 [16, 43] & 19.0 [8, 33] & 28.0 [19, 39] & 32.5 [15, 52] \\*
 &  & {\textit{p} = 0.29} & {\textit{p} = 0.05} & {\textit{p} = 1.00} & {\textit{p} = 0.09} & {\textit{p} = 0.64} \\[1pt]
\multirow[t]{2}{=}{Manufacturability} & 58.3 [37, 78] & 51.7 [28, 73] & 58.3 [40, 77] & 48.3 [25, 72] & 58.3 [45, 73] & 66.7 [46, 88] \\*
 &  & {\textit{p} = 0.25} & {\textit{p} = 0.61} & {\textit{p} = 0.83} & {\textit{p} = 0.51} & {\textit{p} = 0.34} \\[1pt]
\addlinespace[4pt]
\multirow[t]{2}{=}{Fully valid runs} & 5.0 [0, 12] & 4.0 [0, 12] & 7.0 [1, 15] & 3.0 [0, 9] & 2.0 [0, 6] & 7.5 [0, 20] \\*
 &  & {\textit{p} = 1.00} & {\textit{p} = 0.50} & {\textit{p} = 1.00} & {\textit{p} = 1.00} & {\textit{p} = 0.50} \\[1pt]
\multirow[t]{2}{=}{Checks passed per run} & 80.3 [76, 85] & 83.4 [80, 87] & 87.1 [85, 90] & 83.5 [81, 87] & 87.1 [84, 90] & 86.5 [83, 90] \\*
 &  & {\bfseries\boldmath\textit{p} = 0.01} & {\bfseries\boldmath\textit{p} $<$0.001} & {\textit{p} = 0.92} & {\bfseries\boldmath\textit{p} $<$0.001} & {\textit{p} = 0.42} \\[1pt]
\addlinespace[2pt]
Runs & 100 & 100 & 100 & 100 & 100 & 40 \\
\end{longtable}

}
\clearpage

\subsection{Results per Check}
\label{sec:app_results_check}
\Cref{tab:app_results_check} gives the pass rate of every check in every configuration of Opus and Astra.

{%
\setlength{\tabcolsep}{3.2pt}
\renewcommand{\resultscaption}{\caption{Pass rate (\%) of every check per configuration: the share of runs that pass the check among all runs it applies to, over all 20 tasks. Configurations as in \cref{tab:app_configs}. Check codes as in \cref{tab:app_checks}. Both agents perform worse in design rule categories and improve when provided targeted guidance on what rules to consider. D3 fails in 34 (Checklist) and 26 (Checklist + tools) of 100 Opus runs, together 60 of 200 (30\,\%, \cref{sec:checklist}), and in 77 and 74 of 100 Astra runs, together 151 of 200 (76\,\%).}\label{tab:app_results_check}}
\begin{longtable}{@{}>{\raggedright\arraybackslash}p{2.6cm} l >{\raggedright\arraybackslash}p{3.6cm} r r r r r r @{\hspace{10pt}} r r r r r r@{}}
\toprule
 & & & \multicolumn{6}{c}{\textbf{Claude Opus 5.5}} & \multicolumn{6}{c}{\textbf{GPT-6 Astra}} \\
\cmidrule(lr){4-9} \cmidrule(l){10-15}
\textbf{Category} & \textbf{Code} & \textbf{Check} & \rotatebox{90}{Baseline medium} & \rotatebox{90}{Baseline high} & \rotatebox{90}{Checklist} & \rotatebox{90}{Tools} & \rotatebox{90}{Checklist + tools} & \rotatebox{90}{Plan log} & \rotatebox{90}{Baseline medium} & \rotatebox{90}{Baseline high} & \rotatebox{90}{Checklist} & \rotatebox{90}{Tools} & \rotatebox{90}{Checklist + tools} & \rotatebox{90}{Plan log} \\
\midrule
\endfirsthead
\toprule
 & & & \multicolumn{6}{c}{\textbf{Claude Opus 5.5}} & \multicolumn{6}{c}{\textbf{GPT-6 Astra}} \\
\cmidrule(lr){4-9} \cmidrule(l){10-15}
\textbf{Category} & \textbf{Code} & \textbf{Check} & \rotatebox{90}{Baseline medium} & \rotatebox{90}{Baseline high} & \rotatebox{90}{Checklist} & \rotatebox{90}{Tools} & \rotatebox{90}{Checklist + tools} & \rotatebox{90}{Plan log} & \rotatebox{90}{Baseline medium} & \rotatebox{90}{Baseline high} & \rotatebox{90}{Checklist} & \rotatebox{90}{Tools} & \rotatebox{90}{Checklist + tools} & \rotatebox{90}{Plan log} \\
\midrule
\endhead
\midrule
\multicolumn{15}{r@{}}{\footnotesize\textit{continued on the next page}} \\
\endfoot
\bottomrule
\resultscaption \\
\endlastfoot
Model integrity & A1 & Valid solids & 95 & 92 & 95 & 94 & 97 & 95 & 99 & 100 & 100 & 100 & 100 & 100 \\
 & A2 & Body names & 100 & 100 & 100 & 100 & 100 & 100 & 86 & 98 & 98 & 100 & 100 & 100 \\
 & A3 & Parts list complete & 100 & 99 & 100 & 100 & 100 & 100 & 99 & 98 & 100 & 100 & 100 & 100 \\
 & A4 & No interference & 91 & 96 & 98 & 100 & 100 & 98 & 99 & 99 & 99 & 96 & 98 & 95 \\
\addlinespace[2pt]
Layout and parameters & C1 & Shaft axes & 100 & 100 & 98 & 100 & 100 & 100 & 95 & 97 & 98 & 97 & 98 & 95 \\
 & C2 & Axis relation of gear stages & 100 & 100 & 100 & 100 & 100 & 100 & 100 & 100 & 100 & 100 & 100 & 100 \\
 & C3 & Center distances & 100 & 100 & 100 & 100 & 100 & 100 & 100 & 100 & 100 & 100 & 100 & 100 \\
 & C4 & Tip diameters & 100 & 100 & 100 & 98 & 100 & 100 & 100 & 100 & 100 & 100 & 100 & 100 \\
 & C5 & Gear ratio & 100 & 100 & 100 & 100 & 100 & 100 & 100 & 100 & 100 & 100 & 100 & 100 \\
 & C7 & Planetary conditions & 100 & 100 & 100 & 100 & 100 & 100 & 100 & 100 & 100 & 100 & 100 & 100 \\
 & C8 & Belt flanges & 100 & 100 & 80 & 80 & 100 & 100 & 100 & 100 & 100 & 100 & 100 & 100 \\
 & E2 & Bearing arrangement as specified & 98 & 100 & 98 & 100 & 99 & 97 & 82 & 87 & 72 & 84 & 75 & 79 \\
 & K1 & Thread data vs.\ geometry & 100 & 100 & 100 & 100 & 100 & 100 & 100 & 100 & 100 & 100 & 100 & 100 \\
 & K3 & Self-locking & 100 & 100 & 100 & 100 & 100 & 100 & 100 & 100 & 100 & 100 & 100 & 100 \\
\addlinespace[2pt]
Required motion & D2a & Required motion & 95 & 96 & 99 & 97 & 100 & 98 & 98 & 100 & 100 & 99 & 99 & 100 \\
 & C6 & Gear stages engage & 100 & 100 & 100 & 100 & 100 & 100 & 100 & 100 & 100 & 100 & 100 & 100 \\
 & K2 & Drive chain of screw drives & 100 & 100 & 100 & 100 & 100 & 100 & 100 & 100 & 100 & 100 & 100 & 100 \\
 & G1 & Clearance sweep & 99 & 97 & 97 & 96 & 97 & 100 & 95 & 96 & 96 & 98 & 100 & 98 \\
 & G2 & Shift states & 60 & 100 & 100 & 100 & 60 & 100 & 100 & 100 & 100 & 100 & 80 & 100 \\
 & G3 & Stroke sweep & 100 & 100 & 96 & 100 & 96 & 100 & 100 & 100 & 100 & 100 & 100 & 100 \\
\addlinespace[2pt]
No unintended motion & D1 & Nothing floats & 88 & 94 & 100 & 92 & 100 & 98 & 94 & 94 & 100 & 95 & 100 & 100 \\
 & D2b & No unintended motion & 70 & 82 & 89 & 82 & 92 & 88 & 61 & 73 & 69 & 67 & 74 & 60 \\
 & E3 & Bearing ring fixing & 84 & 91 & 85 & 93 & 89 & 85 & 68 & 77 & 91 & 77 & 88 & 84 \\
 & H4 & Layered housing joints & 100 & 100 & 100 & 100 & 100 & 100 & 100 & 100 & 100 & 100 & 100 & 100 \\
\addlinespace[2pt]
Strength & F1 & Bearing life & 88 & 97 & 97 & 94 & 94 & 100 & 98 & 98 & 100 & 98 & 98 & 96 \\
 & F2 & Shaft strength & 99 & 100 & 99 & 100 & 99 & 100 & 100 & 100 & 100 & 100 & 100 & 100 \\
 & F4 & Power screw strength and buckling & 100 & 100 & 100 & 100 & 93 & 100 & 100 & 100 & 100 & 100 & 100 & 100 \\
 & F5 & Power screw flank pressure & 100 & 100 & 100 & 100 & 100 & 100 & 100 & 100 & 100 & 100 & 100 & 100 \\
 & F6 & Static load safety & 100 & 100 & 100 & 100 & 100 & 100 & 100 & 100 & 100 & 100 & 100 & 100 \\
 & F7 & Bolted joints under load & 100 & 100 & 100 & 100 & 100 & 100 & 100 & 100 & 100 & 100 & 100 & 100 \\
\addlinespace[2pt]
Housing & H1 & Seals at the shaft exits & 90 & 92 & 95 & 97 & 98 & 100 & 98 & 98 & 97 & 97 & 98 & 92 \\
 & H2 & Closed oil space & 90 & 85 & 95 & 92 & 90 & 100 & 70 & 78 & 80 & 85 & 80 & 75 \\
 & H3 & Mounting connection & 100 & 99 & 99 & 99 & 100 & 100 & 100 & 100 & 100 & 99 & 100 & 100 \\
\midrule
Correct part usage & B1 & Standard part dimensions & 100 & 100 & 100 & 98 & 100 & 100 & 76 & 93 & 94 & 87 & 89 & 90 \\
 & B2 & Seats of standard parts & 57 & 74 & 88 & 73 & 93 & 92 & 74 & 72 & 87 & 78 & 91 & 85 \\
 & B3 & Bearing abutment heights & 61 & 66 & 82 & 72 & 91 & 81 & 46 & 59 & 77 & 59 & 73 & 80 \\
 & B4 & Screw connections & 82 & 85 & 99 & 92 & 98 & 97 & 65 & 84 & 95 & 84 & 90 & 84 \\
\addlinespace[2pt]
No conflicting constraints & D3 & No double fits & 33 & 30 & 66 & 32 & 74 & 72 & 18 & 14 & 23 & 16 & 26 & 25 \\
 & E1 & Statically determinate support & 78 & 89 & 87 & 82 & 95 & 88 & 42 & 64 & 77 & 64 & 75 & 79 \\
\addlinespace[2pt]
Assemblability & I1 & Assembly by straight motions & 41 & 51 & 78 & 55 & 76 & 80 & 34 & 28 & 38 & 30 & 40 & 45 \\
 & I2 & Tool space at screws and nuts & 84 & 77 & 93 & 82 & 96 & 98 & 54 & 55 & 69 & 58 & 69 & 72 \\
 & I3 & Belt exchange & 100 & 100 & 100 & 100 & 100 & 100 & 100 & 100 & 100 & 100 & 100 & 100 \\
\addlinespace[2pt]
Manufacturability & J1 & Castable housing & 82 & 87 & 90 & 83 & 95 & 96 & 72 & 75 & 73 & 72 & 77 & 88 \\
 & J2 & Moldable housing & 70 & 55 & 88 & 68 & 88 & 83 & 67 & 58 & 70 & 58 & 72 & 67 \\
\midrule
\multicolumn{3}{@{}l}{Runs per configuration} & 100 & 100 & 100 & 100 & 100 & 40 & 100 & 100 & 100 & 100 & 100 & 40 \\
\end{longtable}

}
\clearpage

\subsection{Tokens, Cost, Run Time, and Tool Use}
\label{sec:app_results_cost}
\Cref{tab:app_results_cost} extends the comparison of \cref{sec:effort} to all configurations, and lists the detailed token consumption per model and the cost per run according to model maker API pricing~\cite{pricinganthropic,pricingopenai,pricingmoonshot,pricingdeepseek}. \Cref{tab:app_models_tools} compares the tool use of the six model--harness combinations.

\begin{center}
  \setlength{\tabcolsep}{5pt}
  \begin{tabular}{@{}l l r r r r r r@{}}
\toprule
 & & & \multicolumn{2}{c}{\textbf{Tokens per run}} & \textbf{Cost per run} & \multicolumn{2}{c}{\textbf{Run time (min)}} \\
\cmidrule(lr){4-5} \cmidrule(lr){7-8}
\textbf{Model} & \textbf{Configuration} & \textbf{Runs} & \textbf{total (M)} & \textbf{output (k)} & \textbf{(\$)} & \textbf{mean} & \textbf{median} \\
\midrule
Claude Opus 5.5 & Baseline medium & 100 & 1.90 & 55 & 2.28 & 14.3 & 11.6 \\
(Claude Code) & Baseline high & 100 & 2.93 & 84 & 3.47 & 19.1 & 16.6 \\
 & Checklist & 100 & 3.51 & 100 & 3.99 & 27.7 & 23.1 \\
 & Tools & 100 & 3.67 & 91 & 3.80 & 23.8 & 18.5 \\
 & Checklist + tools & 100 & 4.41 & 102 & 4.45 & 27.3 & 20.6 \\
 & Plan log & 40 & 6.83 & 115 & 5.26 & 29.6 & 26.1 \\
\addlinespace[4pt]
GPT-6 Astra & Baseline medium & 100 & 1.04 & 17 & 2.31 & 10.7 & 9.4 \\
(Codex) & Baseline high & 100 & 1.89 & 32 & 4.09 & 20.9 & 18.9 \\
 & Checklist & 100 & 2.53 & 37 & 4.99 & 23.9 & 23.3 \\
 & Tools & 100 & 2.16 & 33 & 4.46 & 22.2 & 20.0 \\
 & Checklist + tools & 100 & 2.44 & 36 & 4.90 & 25.3 & 22.6 \\
 & Plan log & 40 & 2.87 & 40 & 5.67 & 26.0 & 22.4 \\
\midrule
\begin{tabular}[t]{@{}l@{}}Claude Opus 5.5\\(OpenCode)\end{tabular} & Baseline medium & 100 & 1.88 & 51 & 1.96 & 13.8 & 12.1 \\
\addlinespace[2pt]
\begin{tabular}[t]{@{}l@{}}GPT-6 Astra\\(OpenCode)\end{tabular} & Baseline medium & 100 & 0.66 & 13 & 1.61 & 7.5 & 6.2 \\
\addlinespace[2pt]
\begin{tabular}[t]{@{}l@{}}Kimi K3.1 Pro\\(OpenCode)\end{tabular} & Baseline medium & 100 & 2.73 & 45 & 1.35 & 16.3 & 15.2 \\
\addlinespace[2pt]
\begin{tabular}[t]{@{}l@{}}DeepSeek V4.1 Flash\\(OpenCode)\end{tabular} & Baseline medium & 100 & 8.58 & 148 & 0.13 & 18.8 & 16.9 \\
\addlinespace[2pt]
\bottomrule
\end{tabular}

  \captionof{table}{Token use, cost, and run time per run (means unless stated). DeepSeek V4.1 Flash consumes significantly more tokens but still costs less per run than the others. Astra and Kimi are similarly expensive when run in OpenCode while Astra and Opus are most expensive in their proprietary harnesses. Adding tools and the checklist additionally increases token consumption. Cost is computed based on the model's token consumption and the official model maker's API pricing~\cite{pricinganthropic,pricingopenai,pricingmoonshot,pricingdeepseek}.}
  \label{tab:app_results_cost}
\end{center}

\begin{center}
  \setlength{\tabcolsep}{3.4pt}
  \begin{tabular}{@{}lcccccc@{}}
\toprule
 & Opus 5.5 & Opus 5.5 & GPT-6 Astra & GPT-6 Astra & Kimi K3.1 Pro & DeepSeek V4.1 Flash \\
 & \textit{Claude Code} & \textit{OpenCode} & \textit{Codex} & \textit{OpenCode} & \textit{OpenCode} & \textit{OpenCode} \\
\midrule
Harness tool calls & 27 & 26 & 30 & 21 & 43 & 63 \\
Views (rendered images) & 4.8 & 4.4 & 3.3 & 2.6 & 10.6 & 14.6 \\
Catalog queries & 5.5 & 5.3 & 5.4 & 4.2 & 6.7 & 12.0 \\
Own checks of the model & 6.8 & 6.6 & 7.7 & 6.0 & 12.5 & 12.2 \\
Failed tool calls (\%) & 8 & 9 & 8 & 7 & 11 & 7 \\
Output tokens (k) & 55 & 51 & 17 & 13 & 45 & 148 \\
Run time (min) & 14.3 & 13.8 & 10.7 & 7.5 & 16.3 & 18.8 \\
\bottomrule
\end{tabular}

  \captionof{table}{Tool use of each model--harness combination: the tested open-weight models make more tool calls but can't convert them into higher benchmark scores. Numbers are means per run. Views: rendered images of the model. Catalog queries: scripts that query the parts catalog. Own checks: the agent's own scripts that test its design. Failed tool calls: share of tool calls that returned an error.}
  \label{tab:app_models_tools}
\end{center}

\end{document}